\documentclass[11pt,letterpaper]{article}
\usepackage[margin=1.1in]{geometry}
\usepackage[T1]{fontenc}
\usepackage{lmodern}
\usepackage{microtype}
\usepackage{amssymb,amsmath,amsthm}
\usepackage{enumitem}
\usepackage[hidelinks]{hyperref}
\usepackage[nameinlink,noabbrev]{cleveref}

\hypersetup{
  pdftitle={Optimal Acceleration from Arbitrary First-Order Histories},
  pdfauthor={Nadav Hallak}
}
\newtheorem{theorem}{Theorem}[section]
\newtheorem{proposition}[theorem]{Proposition}
\newtheorem{lemma}[theorem]{Lemma}
\newtheorem{corollary}[theorem]{Corollary}
\theoremstyle{definition}
\newtheorem{aonalgorithm}[theorem]{Algorithm}
\crefname{aonalgorithm}{algorithm}{algorithms}
\Crefname{aonalgorithm}{Algorithm}{Algorithms}

\newcommand{\R}{\mathbb{R}}
\newcommand{\ip}[2]{\left\langle #1,#2 \right\rangle}
\newcommand{\norm}[1]{\left\lVert #1 \right\rVert}

\title{\LARGE\bfseries Optimal Acceleration from\\Arbitrary First-Order Histories}
\author{Nadav Hallak\\[4pt]
  \small The Faculty of Data and Decision Sciences\\
  \small Technion--Israel Institute of Technology, Haifa, Israel\\
  \small\href{mailto:ndvhllk@technion.ac.il}{\texttt{ndvhllk@technion.ac.il}}}
\date{}

\begin{document}
\maketitle

\begin{abstract}
We study smooth convex minimization from a finite history of exact function
values and gradients collected before the continuation method is chosen.
For any prescribed number of further oracle calls, we bound the normalized
objective gap in terms of a history parameter. A single second-order cone
program computes this parameter and initializes an accelerated method that
attains the bound in every dimension. When the number of unexplored
dimensions exceeds the number of remaining oracle calls, no deterministic
method can improve this worst-case bound, even with unrestricted queries
and final outputs.
For each horizon, this dimension threshold is sharp over feasible histories.
Under the same condition, we determine the largest history parameter that
a deterministic method can guarantee with the remaining calls. This gives
an equal-budget benchmark for externally acquired records. Two records with
arbitrarily small individual gains can have unbounded joint value. Moreover,
discarding a record with no current marginal value can increase the optimal
worst-case bound by an arbitrarily large factor after one further observation.
Thus information sufficient for optimal continuation at a fixed horizon
need not suffice for optimal use of future information.

\end{abstract}

\begin{quote}

\end{quote}

\section{Introduction}

We consider the unconstrained problem
\[
f^\star=\min_{x\in\R^n}f(x),
\]
where $f:\R^n\to\R$ is convex, has an $L$-Lipschitz continuous
gradient, and attains its minimum. We assume that $L>0$ is known
and access $f$ through a first-order oracle returning
$(f(x),\nabla f(x))$ at a queried point $x$.

Suppose that, before the method responsible for the remaining
evaluations is chosen, exact first-order information is already
available at a finite nonempty set of points,
\[
\mathcal H=\{(x_i,f_i,g_i)\}_{i=0}^{m-1},
\qquad f_i=f(x_i),\quad g_i=\nabla f(x_i).
\]
Such records may come from any earlier optimization or evaluation procedure
applied to the same objective. Motivating examples include switching from
nonlinear conjugate-gradient to accelerated steps, as in
C+AG~\cite{karimi2024nonlinear}, and observations collected at trial points
subsequently rejected by derivative-based line searches~\cite[Section~4]{hager2005descent}.
Our setting permits arbitrary observation locations, assuming exact values
and gradients throughout. Only subsequent oracle calls count toward the remaining budget.

Each observation restricts the smooth convex objectives consistent
with the history and, consequently, their possible minimizers and
optimal values. Restarting from a single candidate point can discard
some of these restrictions. We study objective-gap guarantees based on
the complete history and a prescribed number of further evaluations.
Each guarantee must hold for every compatible
objective and every one of its minimizers. We allow all deterministic
continuation methods, with unrestricted query locations and final
outputs, including outputs that have not been evaluated.

History-dependent accelerated guarantees are well established.
The optimized gradient method with memory (OGMM) of Florea and
Nesterov~\cite{florea2025optimal} adjusts such guarantees using stored
first-order data. The subgame perfect gradient method (SPGM) of
Grimmer, Shu, and Wang~\cite{grimmer2026subgame} establishes
conditional minimax optimality along its own histories against
gradient-span continuations. For arbitrary inherited histories, we show
that the strongest accelerated potential supported by the history determines
the optimal worst-case guarantee among all deterministic continuations
when the unexplored dimension is sufficiently large.

For each feasible history, we characterize the largest coefficient
$\vartheta_{\mathcal H}$ supported by the standard accelerated
potential and compute it through a second-order cone program.
An accelerated continuation initialized from this program guarantees,
after $q\ge0$ further evaluations,
\begin{equation}
f(x_{\rm out})-f^\star
\le
\frac{L\norm{x_0-x^\star}^2}
     {2\mathsf W_q(\vartheta_{\mathcal H})},
\qquad x^\star\in\arg\min f,
\label{eq:history-accelerated-rate}
\end{equation}
where $x_0$ is a fixed reference point in the history and
$\mathsf W_q$ is the standard accelerated continuation map
(\Cref{eq:output-value-map}). The method does not require a bound
on $\norm{x_0-x^\star}$; this distance only normalizes the guarantee.
The bound holds in every dimension. \Cref{thm:post-response-output} establishes
that its coefficient is optimal among all deterministic
continuations whenever
\[
\dim K_{\mathcal H}^{\perp}\ge q+1,
\qquad
K_{\mathcal H}
=
\operatorname{span}\{x_i-x_0,g_i:0\le i<m\}.
\]
Here \(K_{\mathcal H}^{\perp}\) consists of the directions orthogonal to
every inherited gradient and query displacement from \(x_0\). The \(m\)
records supply \(m\) gradients and at most \(m-1\) nonzero displacements,
so \(n\ge 2m+q\) suffices for \(q\) remaining queries.
With only \(q\) unexplored directions, a two-record history already admits
a strictly better guarantee (\Cref{prop:sharp-fixed-history}).
To prove exactness, we use the dual solution of the history program
to extend SPGM's hard chain while preserving every inherited value and
gradient. For each deterministic continuation, a resisting oracle orients
one direction per query and chooses the final sign after the method
selects its output. A single smooth convex objective then realizes the
entire transcript and gives the matching lower bound.

The characterization also determines the largest history parameter
that can be guaranteed by spending additional first-order
evaluations. This gives an exact worst-case acquisition benchmark
against which a realized batch can be assessed
(\Cref{thm:standard-acquisition,eq:oracle-budget-gain}).
Two observations with arbitrarily small individual gains can have
unbounded joint value. Moreover, even with uniformly bounded data,
deleting a strictly inactive record can cause an arbitrarily large
loss after a subsequent observation
(\Cref{thm:unbounded-complementarity,thm:no-threshold-deletion}).
Consequently, the incumbent, aggregation point, and history
parameter suffice for optimal continuation from the current
history, but need not suffice to incorporate future information
optimally.

\subsection{Related Work}
\label{sec:related}

Drori and Teboulle~\cite{drori2014performance} introduced performance
estimation for analyzing and designing first-order methods.
Drori~\cite{drori2017exact} established exact smooth convex oracle
complexity for unrestricted first-order methods under an initial
distance bound in sufficiently high dimension. For a nonstationary
singleton history, our parameter satisfies $\vartheta_{\mathcal H}=2$,
and $\mathsf W_q(2)$ recovers the classical OGM coefficient with
$N=q+1$ total oracle calls and an unevaluated final output. In this case
\(\dim K_{\mathcal H}=1\), so \eqref{eq:output-dimension} also recovers
Drori's threshold \(n\ge N+1\). Drori~\cite{drori2026weighted} considers weighted initial
conditions on squared distance, objective gap, and squared
gradient norm.

Grimmer, Shu, and Wang~\cite[Theorem~1]{grimmer2026subgame} determine
the continuation value along SPGM trajectories in the gradient-span game.
Their Remark~1 observes that backward induction yields a subgame-perfect
equilibrium whose method agrees with SPGM on those trajectories. The
remark leaves the actions and values at other legal histories implicit.
An inherited history can also be unreachable under any gradient-span
strategy. For example, the second query in the construction of
\Cref{thm:unbounded-complementarity} lies outside \(x_0+\operatorname{span}\{g_0\}\).
For any feasible history satisfying \eqref{eq:output-dimension},
\Cref{thm:post-response-output} gives the exact value
\(\mathsf W_q(\vartheta_{\mathcal H})\) from one conic program on the
records, even when subsequent queries and the final output are unrestricted.
On full-memory SPGM trajectories, \(\vartheta_{\mathcal H}\)
\hyperref[par:spgm-correspondence]{equals SPGM's potential coefficient}.

The closest algorithmic antecedent is
OGMM~\cite{florea2025optimal}. Its full-memory guarantee adjustment
uses the same quadratic objective over simplex weights as
\eqref{eq:ogmm-homogenization}. Our history program uses the best stored
upper bound as its target. The matching lower bound in
\Cref{thm:post-response-output} establishes conditional minimax optimality.

Grimmer and Wang~\cite[Section~4.2]{grimmer2026implicit}
characterize compatible minimizer information and derive
primal--dual guarantees using a supplied distance bound.
Our characterization concerns continuation with a prescribed oracle
budget and no supplied distance bound.
Luner and Grimmer~\cite[Theorem~3.4]{luner2026practical}
prove conditional optimality for their full-memory backtracking-free
method initialized with the correct \(L\). Their result compares
gradient-span methods along generated histories against oracles satisfying
selected interpolation inequalities. Our lower bound is realized
by a single smooth convex function consistent with all inherited
records and subsequent responses.

\section{The Value of a First-Order History}
\label{sec:history-compression}

We begin by characterizing the minimizers
and optimal values that remain possible given
the observed history.

For $L>0$ and a finite nonempty history
$\mathcal H=\{(x_i,f_i,g_i)\}_{i=0}^{m-1}$, define the class of
compatible objectives by
\begin{equation}
 \mathcal F_L(\mathcal H)
 =\left\{f\in C^{1,1}_L(\R^n):
 \begin{array}{l}
 f\text{ is convex},\quad \arg\min f\ne\varnothing,\\
 f(x_i)=f_i,\quad \nabla f(x_i)=g_i
 \quad(i=0,\ldots,m-1)
 \end{array}\right\}.
 \label{eq:compatible-function-class}
\end{equation}
We call $\mathcal H$ \emph{feasible} if
$\mathcal F_L(\mathcal H)\ne\varnothing$ and assume throughout
that this holds. We take $x_0$ as the reference point for measuring
distance to a minimizer. No restriction is imposed on how the
history points were chosen.

For a fixed differentiable objective \(f\), define the gradient-step
operator and transformed value by
\begin{equation}
 \mathsf T_L(x)=x-\frac1L\nabla f(x),
 \qquad
 F(x)=f(x)-\frac1{2L}\norm{\nabla f(x)}^2.
 \label{eq:gradient-step-notation}
\end{equation}
At the recorded points, every compatible objective gives the same
gradient-step point and transformed value, which we denote by
\begin{equation}
 p_i=\mathsf T_L(x_i)=x_i-\frac1L g_i,
 \qquad
 F_i=F(x_i)=f_i-\frac1{2L}\norm{g_i}^2.
 \label{eq:history-transform}
\end{equation}
These quantities also simplify the smooth convex interpolation
conditions. By \cite[Theorem~4]{taylor2017interpolation}, there exists
an $L$-smooth convex function matching all recorded values and
gradients if and only if
\begin{equation}
 Q_{ij}:=F_i-F_j-\ip{g_j}{p_i-p_j}\ge0
 \qquad\text{for every }i,j.
 \label{eq:history-interpolation}
\end{equation}
By \(L\)-smoothness and the definition of \(p_i\), 
\[
 f(p_i)\le F_i
 \qquad\text{for every }f\in\mathcal F_L(\mathcal H),
\]
so each record provides a candidate point with an upper bound on
its objective value, without another oracle call. We select the
candidate with the smallest such bound, breaking ties by record index, and set
\begin{equation}
 U=\min_i F_i,
 \qquad
 b=\min\arg\min_i F_i.
 \label{eq:history-incumbent}
\end{equation}
We call $p_b$ the \emph{incumbent point} and $U$ the \emph{incumbent upper bound}. For every
$f\in\mathcal F_L(\mathcal H)$, it satisfies
\(
 \min_x f(x)\le f(p_b)\le U.
\)

\subsection{Compatible Minimizers}

To derive a bound from the records, we need to know which minimizers
and optimal values are still possible. Define
\[
 \mathcal M(\mathcal H)
 =\{(x,f(x)):f\in\mathcal F_L(\mathcal H),\ x\in\arg\min f\}.
\]
For each record, define the affine function
\begin{equation}
  \ell_i(x)=F_i+\ip{g_i}{x-p_i}.
  \label{eq:history-lower-model}
\end{equation}

\begin{proposition}[Compatible minimizer set]
\label{prop:possible-minimizers}
A pair $(x,\phi)\in\R^n\times\R$ belongs to
$\mathcal M(\mathcal H)$ if and only if
\begin{equation}
  \ell_i(x)\leq\phi\leq F_i,
  \qquad i=0,\ldots,m-1.
\label{eq:possible-minimizer-polyhedron}
\end{equation}
Consequently, $\mathcal M(\mathcal H)$ is a
polyhedron in $\R^{n+1}$.
\end{proposition}

\begin{proof}
Append the candidate minimizer record $(x,\phi,0)$
to $\mathcal H$. By the smooth convex interpolation
theorem \cite[Theorem~4]{taylor2017interpolation},
the augmented data are interpolable if and only if
all pairwise interpolation inequalities hold.
Since $\mathcal H$ is feasible, the only new
inequalities are
\[
Q_{i\star}=F_i-\phi\geq0,
\qquad
Q_{\star i}=\phi-\ell_i(x)\geq0.
\]
These are precisely \eqref{eq:possible-minimizer-polyhedron}.
The interpolating function has zero gradient at $x$,
so $x$ is a global minimizer with value $\phi$.
This proves both directions.
\end{proof}

The resulting polyhedron describes all minimizers and
optimal values consistent with the history. We now use
this characterization to determine the strongest
accelerated potential that holds uniformly over these
possibilities. Such a potential provides an initial
state for accelerated continuation without additional
oracle evaluations.

\subsection{Conic Formulation of the History Parameter}

\Cref{prop:possible-minimizers} characterizes all
minimizer--value pairs consistent with the history. We
now seek a single point $z$ and the largest coefficient
$\vartheta$ for which an accelerated potential inequality
holds uniformly over all these possibilities. Specifically,
for $\vartheta\geq0$, we call $z\in\R^n$ an aggregation
point for coefficient $\vartheta$ if
\begin{equation}
  \vartheta(U-\phi)+\frac L2\norm{z-x}^2
  \leq
  \frac L2\norm{x_0-x}^2
  \qquad\text{for every }(x,\phi)\in\mathcal M(\mathcal H).
  \label{eq:history-prerate-definition}
\end{equation}

The potential in \eqref{eq:history-prerate-definition}
is the standard pre-rate potential underlying OGM and
SPGM \cite{grimmer2026subgame}. SPGM maximizes its
coefficient using the observed history along its own
trajectories. OGMM similarly optimizes history-dependent
accelerated guarantees, using a simplex-constrained
quadratic program \cite{florea2025optimal}.
We use the term \emph{history parameter} for the
supremum of feasible coefficients when the potential
is required to hold uniformly over all minimizer pairs
compatible with the raw history:
\[
  \vartheta_{\mathcal H}
  :=
  \sup\left\{
  \vartheta\geq0:
  \text{there exists an aggregation point for }\vartheta
  \right\}.
\]

The history parameter is relative to the chosen reference record $x_0$.
Any recorded point may serve as the reference, but changing it can change
both $\vartheta_{\mathcal H}$ and the distance appearing in the guarantee.
Coefficients obtained with different references are therefore not directly
comparable. All information-acquisition and deletion comparisons below
keep the reference fixed.

To compute the history parameter directly from the raw
records, define
\begin{equation}
  r_i=\ell_i(x_0)-U.
  \label{eq:history-ri}
\end{equation}
The following theorem computes $\vartheta_{\mathcal H}$ by a second-order cone program.

\begin{theorem}[Conic formulation of the history parameter]
\label{thm:history-compression}
The history parameter is given by
\begin{equation}
  \vartheta_{\mathcal H}
  =
  \sup_{\lambda\in\R_+^m}
  \left\{
    \boldsymbol 1^\top\lambda:
    \frac1{2L}
    \norm{\sum_{i=0}^{m-1}\lambda_i g_i}^2
    \le
    \sum_{i=0}^{m-1}\lambda_i r_i
  \right\}.
  \label{eq:history-socp}
\end{equation}
If \(\vartheta_{\mathcal H}<\infty\), the supremum in \(\eqref{eq:history-socp}\) is a maximum.
For any optimal solution \(\lambda^\star\) of
\eqref{eq:history-socp}, let
\begin{equation}
  z_{\mathcal H}
  =x_0-\frac1L\sum_i\lambda_i^\star g_i.
  \label{eq:history-z}
\end{equation}
Then \(z_{\mathcal H}\) satisfies \Cref{eq:history-prerate-definition}
with coefficient \(\vartheta_{\mathcal H}\). If the value is infinite,
\(p_b\) minimizes every compatible objective.
\end{theorem}

\begin{proof}
Let $S$ denote the supremum in \eqref{eq:history-socp}.
For any feasible $\lambda$, set
\[
 v=\boldsymbol1^\top\lambda,\qquad
 d=\sum_i\lambda_i g_i,\qquad
 z=x_0-\frac{d}{L}.
\]
For every $(x,\phi)\in\mathcal M(\mathcal H)$,
the interpolation inequalities give
\[
 Q_{\star i}(x,\phi)
 =\phi-\ell_i(x)\ge0,
 \qquad
 Q_{\star i}(x,\phi)+r_i
 =\phi-U+\ip{g_i}{x_0-x}.
\]
Consequently,
\begin{align*}
 v(U-\phi)+\frac L2\norm{z-x}^2
              -\frac L2\norm{x_0-x}^2 &=
 -\sum_i\lambda_iQ_{\star i}(x,\phi)
 +\frac{\norm{d}^2}{2L}
 -\sum_i\lambda_i r_i
 \le0,
\end{align*}
where the inequality follows from $\lambda\ge0$
and conic feasibility. Thus $z$ is an
aggregation point for coefficient $v$, proving
$S\le\vartheta_{\mathcal H}$.

Conversely, suppose $(v,z)$ satisfies
\eqref{eq:history-prerate-definition}, and set
$d=L(x_0-z)$. The affine function
\[
 T(x,\phi)=v(\phi-U)+\ip{d}{x_0-x}
           -\frac{\norm{d}^2}{2L}
\]
is nonnegative on the nonempty polyhedron
$\mathcal M(\mathcal H)$, described by
$Q_{\star i}\ge0$ and $Q_{i\star}\ge0$.
The affine Farkas lemma therefore gives
$\lambda,\mu\in\R_+^m$ and $c\ge0$ such that
\begin{equation}
\label{eq:545}
 T(x,\phi)
 =\sum_i\lambda_iQ_{\star i}(x,\phi)
  +\sum_i\mu_iQ_{i\star}(x,\phi)+c
\end{equation}
identically on $\R^{n+1}$.

Matching the coefficients of $x$ and $\phi$
yields
\begin{equation}
\label{eq:farkas-coefficients}
 d=\sum_i\lambda_i g_i,\qquad
 v=\boldsymbol1^\top\lambda-
   \boldsymbol1^\top\mu.
\end{equation}
Evaluating \eqref{eq:545} at $(x_0,U)$, using
\(
 Q_{\star i}(x_0,U)=-r_i,
 Q_{i\star}(x_0,U)=F_i-U,
\)
gives
\begin{equation}
\label{eq:farkas-feasibility}
 \sum_i\lambda_i r_i-\frac{\norm{d}^2}{2L}
 =\sum_i\mu_i(F_i-U)+c\ge0.
\end{equation}
Hence $\lambda$ satisfies the conic constraint
in \eqref{eq:history-socp}, and
$v\le\boldsymbol1^\top\lambda\le S$.
Taking the supremum over valid potential
coefficients proves $\vartheta_{\mathcal H}\le S$.

If $S<+\infty$, the conic feasible set is
closed and contained in the compact set
$\{\lambda\ge0:\boldsymbol1^\top\lambda\le S\}$.
Thus the maximum is attained, and the
first part of the proof yields the aggregation
point \eqref{eq:history-z}.

If $S=+\infty$, choose feasible $\lambda^k$
with $v_k=\boldsymbol1^\top\lambda^k\to+\infty$.
Their associated potentials give, for every
compatible minimizer $x^\star$,
\[
 0\le f(p_b)-f^\star\le U-f^\star
 \le\frac{L\norm{x_0-x^\star}^2}{2v_k}.
\]
Letting $k\to\infty$ proves
$f(p_b)=f^\star=U$.
\end{proof}

For finite \(\vartheta_{\mathcal H}\), dropping the squared term from
\Cref{eq:history-prerate-definition} and using \(f(p_b)\le U\) gives
\begin{equation}
 f(p_b)-f^\star\le
 \frac{L\norm{x_0-x^\star}^2}{2\vartheta_{\mathcal H}}
 \quad\bigl(f\in\mathcal F_L(\mathcal H),\ x^\star\in\arg\min f\bigr).
 \label{eq:history-gap}
\end{equation}

The history parameter is monotone under the addition of
first-order observations, as is the case for the dynamic
pre-rates in SPGM \cite{grimmer2026subgame}. The following
proposition establishes this property for arbitrary
feasible history extensions and gives a quantitative
refinement: an improvement in the incumbent upper bound
alone guarantees a proportional increase in the history
parameter.

\begin{proposition}[Monotonicity and sensitivity to the incumbent bound]
\label{prop:history-monotonicity}
Let \(\mathcal H^+\) be a feasible extension of \(\mathcal H\) with
the same reference point \(x_0\) and smoothness constant \(L\), and
let \(U^+\) denote its incumbent upper bound. Then
\(\vartheta_{\mathcal H^+}\ge\vartheta_{\mathcal H}\ge2\), with
\(\vartheta_{\mathcal H}=+\infty\) whenever \(g_0=0\).
If \(t:=\vartheta_{\mathcal H}<+\infty\), the following sharper bound holds:
\begin{equation}
 \vartheta_{\mathcal H^+}\ge
 t\left(1+\frac{U-U^+}{\xi_{\mathcal H}}\right),
 \qquad
 \xi_{\mathcal H}:=\frac{\sum_i\lambda_i^\star r_i}{t}>0,
 \label{eq:incumbent-acquisition}
\end{equation}
where \(\lambda^\star\) is any optimal solution of
\eqref{eq:history-socp} for \(\mathcal H\).
\end{proposition}

\begin{proof}
We first establish the lower bound using the conic program
\eqref{eq:history-socp} for \(\mathcal H\). Let \(e_0\in\R^m\)
be the coordinate vector associated with the reference record.
If \(g_0=0\), the interpolation inequalities
\eqref{eq:history-interpolation} give \(F_i\ge F_0\) for every \(i\).
Thus \(U=F_0\) and \(r_0=0\), so \(\lambda=\alpha e_0\)
satisfies the conic constraint for every \(\alpha\ge0\).
Its objective value is \(\alpha\), proving
\(\vartheta_{\mathcal H}=+\infty\). If \(g_0\ne0\), then
\(r_0=F_0-U+\norm{g_0}^2/L\ge\norm{g_0}^2/L\).
Consequently, \(\lambda=2e_0\) satisfies the same conic constraint
and has objective value \(2\), proving \(\vartheta_{\mathcal H}\ge2\).

Next, since \(\mathcal H^+\) retains every record in \(\mathcal H\),
\(\mathcal M(\mathcal H^+)\subseteq\mathcal M(\mathcal H)\) and
\(U^+\le U\). Hence any coefficient and aggregation point satisfying
the potential inequality \eqref{eq:history-prerate-definition} for
\(\mathcal H\) also satisfy it for \(\mathcal H^+\).
Taking suprema over these coefficients proves monotonicity.

For the sharper bound, suppose \(t=\vartheta_{\mathcal H}<+\infty\)
and choose an optimal solution \(\lambda^\star\) of
\eqref{eq:history-socp}, which exists by
\Cref{thm:history-compression}. Set
\[
 d=\sum_i\lambda_i^\star g_i,
 \qquad s=\sum_i\lambda_i^\star r_i.
\]
The conic constraint gives \(s\ge\norm{d}^2/(2L)\ge0\), and
\(\boldsymbol1^\top\lambda^\star=t\ge2\).
If \(d=0\), every nonnegative multiple \(a\lambda^\star\)
would satisfy this constraint, with objective value \(at\),
contradicting finiteness of \(t\). Thus \(d\ne0\).
If \(s>\norm{d}^2/(2L)\), scaling \(\lambda^\star\) by a factor
slightly larger than one would still satisfy the constraint and
increase the objective, contradicting optimality. Therefore
\(s=\norm{d}^2/(2L)=t\xi_{\mathcal H}>0\).

Set \(\Delta=U-U^+\ge0\). For each retained record,
\eqref{eq:history-ri} gives \(r_i^+=r_i+\Delta\).
For \(a\ge0\), extend \(a\lambda^\star\) by assigning zero
coefficients to the added records. Substitution into
\eqref{eq:history-socp} for \(\mathcal H^+\) shows that this
extended vector satisfies its conic constraint exactly when
\[
 a^2s\le a(s+t\Delta).
\]
The choice \(a=1+t\Delta/s=1+\Delta/\xi_{\mathcal H}\)
satisfies this inequality with equality. The extended vector
therefore has objective value \(at\) in the program for
\(\mathcal H^+\), proving \eqref{eq:incumbent-acquisition}.
If \(\Delta>0\), then \(a>1\), so
\(\vartheta_{\mathcal H^+}>\vartheta_{\mathcal H}\).
\end{proof}

The simplex weights in the full-memory method of
Florea and Nesterov~\cite[Section~4.4]{florea2025optimal} can be
recovered from the conic multipliers. Writing $\lambda=ta$ with
$t=\boldsymbol1^\top\lambda>0$ and
$a\in\Delta_m:=\{a\in\R_+^m:\boldsymbol1^\top a=1\}$,
the conic constraint becomes
\begin{equation}
 \max_{a\in\Delta_m}
 \left\{
   \sum_i a_i\ell_i(x_0)
   -\frac{t}{2L}\norm{\sum_i a_i g_i}^2
 \right\}\ge U.
 \label{eq:ogmm-homogenization}
\end{equation}
With \(t=LA+1\), the expression being maximized is their full-memory
quadratic objective. OGMM uses the transformed value of its current
record as the target. Here the target is the smallest stored value
\(U=\min_i F_i\), and \eqref{eq:history-socp} maximizes the admissible \(t\).

\subsection{Dual Formulation and Basic Properties}

The inequalities \(\ell_i(z)\le\phi\) in
\Cref{prop:possible-minimizers} define affine cuts on the set of
compatible minimizer--value pairs. Their maximum is convex and
piecewise affine, but need not lie below the objective everywhere.

These affine cuts also arise from the primal-dual bound of Florea and Nesterov \cite[Section~2.1]{florea2025optimal}, which depends on a point and a gradient variable.
It bounds a compatible objective from below
when evaluated at the actual gradient at that point. At a candidate
minimizer the gradient must be zero; in the Euclidean setting,
fixing it to zero reduces their bound to $\max_i\ell_i$.
Grimmer and Wang \cite[Sections~3.2 and~4.2]{grimmer2026implicit}
use these affine cuts to characterize worst-case minimizer
placements under a prescribed distance bound and derive
associated primal-dual certificates.
We adapt the duality argument of
\cite[Lemma~10]{grimmer2026subgame} to arbitrary feasible raw
histories, without relying on auxiliary potential states.
The following result gives a dual representation
of the history parameter without a prescribed distance bound
and makes uniqueness of the optimal pair explicit.
This pair supplies both a verification of optimality and the
point and margin needed for the matching lower-bound construction
in \Cref{sec:compatible-hard-instance}.

\begin{proposition}[Dual representation]
\label{thm:history-dual}
If \(\vartheta_{\mathcal H}<+\infty\), then
\begin{equation}
  \vartheta_{\mathcal H}
  =
  \min_{\substack{z\in\R^n,\ \xi>0\\
  \ell_i(z)\le U-\xi\ \text{for all }i}}
  \frac{L\norm{x_0-z}^2}{2\xi}.
  \label{eq:history-dual}
\end{equation}
The minimum is uniquely attained. For every optimal multiplier vector
\(\lambda^\star\) of \eqref{eq:history-socp}, the unique minimizer
\((z,\xi)\) of \eqref{eq:history-dual} satisfies
\begin{equation}
  z=z_{\mathcal H},
  \qquad
  \vartheta_{\mathcal H}
  =\frac{L\norm{x_0-z_{\mathcal H}}^2}{2\xi},
  \label{eq:history-dual-identity}
\end{equation}
where \(z_{\mathcal H}\) is defined in \eqref{eq:history-z}.
The vector \(\sum_i\lambda_i^\star g_i\) is unique: every optimal
multiplier vector \(\lambda^\star\) of \eqref{eq:history-socp}
yields the same sum.
\end{proposition}

\begin{proof}
We apply the same conic duality calculation as
\cite[Lemma~10 and Appendix~A]{grimmer2026subgame}.
Rewrite \eqref{eq:history-socp} using an auxiliary variable \(d\)
constrained by \(d=\sum_i\lambda_i g_i\).
Using multipliers \(\alpha\ge0\) for the quadratic inequality and
\(w\in\R^n\) for this equality, maximization of the Lagrangian
over \(\lambda\ge0\) and \(d\in\R^n\) gives the dual
\[
 \inf_{\alpha>0,\,w\in\R^n}
 \left\{\frac{L\norm w^2}{2\alpha}:
 \ip{g_i}{w}-\alpha r_i\ge1\quad\text{for every }i\right\}.
\]
The case \(\alpha=0\) gives an infinite dual objective.
The substitutions \(\xi=1/\alpha\) and \(z=x_0-w/\alpha\)
give \eqref{eq:history-dual}, since
\(\ip{g_i}{x_0-z}-r_i=U-\ell_i(z)\).
Finiteness implies \(r_0>0\) by \Cref{prop:history-monotonicity},
so \(\lambda_0=\varepsilon\) and \(\lambda_i=\varepsilon^2\)
for \(i\ne0\) strictly satisfy the constraints of
\eqref{eq:history-socp} for sufficiently small \(\varepsilon>0\).
Slater's condition therefore gives equality of the optimal values
and dual attainment.

For any optimal solutions \(\lambda^\star\) of
\eqref{eq:history-socp} and \((\alpha,w)\) of its dual,
stationarity in \(d\) and complementary slackness give
\[
 d=\sum_i\lambda_i^\star g_i
 =\frac{Lw}{\alpha}=L(x_0-z),
 \qquad
 t:=\boldsymbol1^\top\lambda^\star
 =\frac{\alpha\norm d^2}{2L}>0.
\]
Hence \(z=z_{\mathcal H}\) and
\(\xi=\norm d^2/(2Lt)\), proving \eqref{eq:history-dual-identity}.
Fixing any primal optimum uniquely determines \((z,\xi)\);
fixing this dual pair determines the same \(d\) for every
primal optimum. This proves both uniqueness claims.
\end{proof}

For finite \(\vartheta_{\mathcal H}\), \Cref{thm:history-dual}
identifies \(\xi_{\mathcal H}\) from \eqref{eq:incumbent-acquisition}
as the optimal dual margin. For any optimal \(\lambda^\star\), the
tight conic constraint and complementary slackness give
\begin{equation}
 d=\sum_i\lambda_i^\star g_i,
 \qquad
 \xi_{\mathcal H}
 =\frac{\sum_i\lambda_i^\star r_i}{\vartheta_{\mathcal H}}
 =\frac{\norm{d}^2}{2L\vartheta_{\mathcal H}},
 \label{eq:history-xi}
\end{equation}
and
\begin{equation}
 \ell_i(z_{\mathcal H})\le U-\xi_{\mathcal H},
 \qquad
 \lambda_i^\star>0\Longrightarrow
 \ell_i(z_{\mathcal H})=U-\xi_{\mathcal H}.
 \label{eq:active-cut-condition}
\end{equation}
The next result treats \(\vartheta_{\mathcal H}=+\infty\).
Normalizing a sequence of feasible multipliers with diverging
objective values and passing to a limit yields a certificate that
the incumbent \(p_b\) already minimizes every compatible objective.

\begin{corollary}[Exact-solution test]
\label{cor:history-exact-solution}
The SOCP in \eqref{eq:history-socp} is unbounded if and only if every
compatible function has optimal value \(U\). Equivalently, there exists \(w\in\R_+^m\) such that
\begin{equation}
  \boldsymbol 1^\top w=1,
  \qquad
  \sum_i w_i g_i=0,
  \qquad
  \sum_i w_i r_i=0.
  \label{eq:history-exact-ray}
\end{equation}
In this case, \(p_b\) is a minimizer for every objective compatible with
\(\mathcal H\).
\end{corollary}

\begin{proof}
First, suppose the SOCP is unbounded. To obtain the certificate
\eqref{eq:history-exact-ray}, choose feasible $\lambda^k$ with
$t_k=\boldsymbol1^\top\lambda^k\to\infty$.
The normalized vectors $w^k=\lambda^k/t_k$ lie in the simplex,
so a subsequence converges to $w$ in the simplex.
The conic constraint gives
\[
 \frac1{2L}\norm{\sum_i w_i^k g_i}^2
 \le \frac1{t_k}\sum_i w_i^k r_i.
\]
The sums $\sum_i w_i^k r_i$ are bounded on the simplex and
nonnegative by this inequality. Passing to the limit gives $\sum_i w_i g_i=0$ and
$\sum_i w_i r_i\ge0$.
By definition and affinity of $\ell_i$,
$r_i+Q_{\star i}(x,\phi)=\phi-U+\ip{g_i}{x_0-x}$
for every $(x,\phi)\in\mathcal M(\mathcal H)$.
Multiplying by $w_i$ and summing, using $\sum_iw_i=1$ and
$\sum_iw_ig_i=0$, yields
\[
 \sum_i w_i r_i
 =\phi-U-\sum_i w_iQ_{\star i}(x,\phi)
 \le0.
\]
Here $\phi\le U$ and $Q_{\star i}(x,\phi)\ge0$.
Thus $\sum_iw_ir_i=0$, proving
\eqref{eq:history-exact-ray}.
Conversely, any $w$ satisfying \eqref{eq:history-exact-ray} generates
the feasible ray $\lambda=tw$, $t\ge0$, with objective value $t$,
so the SOCP is unbounded.

Next, let $w$ satisfy \eqref{eq:history-exact-ray}.
Since $\ell_i(x)=U+r_i+\ip{g_i}{x-x_0}$, the three equalities in
\eqref{eq:history-exact-ray} give, for every $x$,
\[
 \sum_iw_i\ell_i(x)
 =U\sum_iw_i+\sum_iw_ir_i
  +\ip{\sum_iw_ig_i}{x-x_0}
 =U.
\]
Every compatible minimizer--value pair therefore satisfies
$U=\sum_iw_i\ell_i(x)\le\phi\le U$.
Hence every compatible function has optimal value $U$.

Finally, if every compatible function has optimal value $U$,
then \eqref{eq:history-prerate-definition} holds with $z=x_0$
for every $\vartheta\ge0$. By \Cref{thm:history-compression},
the SOCP is unbounded, completing the equivalences.
In this case, $\min f=U$ and $f(p_b)\le U$ for every compatible
$f$, so $p_b$ is a common minimizer.
\end{proof}

\paragraph{Full-memory SPGM correspondence.}
\label{par:spgm-correspondence}
On histories generated by full-memory SPGM, identify
$x_i^+=p_i$, $f_i^+=F_i$, and $f_{m-1/2}^+=U$
in \cite[Section~3.2]{grimmer2026subgame}.
Setting the multipliers of earlier potential inequalities to zero
then gives \eqref{eq:history-socp}, so the SPGM optimum is at least
$\vartheta_{\mathcal H}$. Conversely, every compatible objective gives
the same responses along the deterministic SPGM history, so its earlier
potential inequalities hold for every compatible minimizer.
\Cref{thm:history-compression} therefore gives the reverse bound.

\section{Exact Conditional Oracle Complexity}
\label{sec:augmented-subgame}

In \Cref{sec:history-compression}, we determined the largest coefficient
$\vartheta_{\mathcal H}$ for which the potential inequality \eqref{eq:history-prerate-definition}
holds. We now turn to the optimal objective-gap guarantee attainable from the same
history using at most $q$ additional first-order evaluations. 
We will show that our characterization is exact when sufficiently many directions remain orthogonal to the history span
\begin{equation}
  K_{\mathcal H}
  =\operatorname{span}\{x_i-x_0,g_i:i=0,\ldots,m-1\}.
  \label{eq:augmented-history-span}
\end{equation}
For a \textit{potential coefficient} \(t\ge0\), define the OGM update maps
\cite{kim2016optimized,grimmer2026subgame}
\begin{equation}
  \mathsf P(t)=t+1+\sqrt{1+2t},
  \qquad
  \mathsf R(t)=t+\frac{1+\sqrt{1+4t}}2.
  \label{eq:ogm-maps}
\end{equation}
One oracle call updates the potential coefficient from $t$ to $\mathsf P(t)$.
The output step converts $t$ into an \textit{objective-gap coefficient}
$\mathsf R(t)$ without an oracle call. For any integer $q\ge0$, we apply
$q$ updates to $\vartheta_{\mathcal H}$ and then take the output step to obtain
the \textit{terminal~coefficient} $\mathsf W_q(\vartheta_{\mathcal H})$, where
\begin{equation}
 \mathsf W_q(t)=\mathsf R\bigl(\mathsf P^q(t)\bigr).
 \label{eq:output-value-map}
\end{equation}
Here $\mathsf P^q$ denotes $q$-fold composition, with $\mathsf P^0$ the identity.
To include the exact-solution case, we set
\(\mathsf P(+\infty)=\mathsf R(+\infty)=\mathsf W_q(+\infty)=+\infty\).

For each $f\in\mathcal F_L(\mathcal H)$ and $x^\star\in\arg\min f$, write
$D_\star=\norm{x_0-x^\star}$. The reference point $x_0$ is fixed, but
$D_\star$ may depend on the choice of minimizer. The method receives
no bound on this distance.

To illustrate the role of \(\mathsf R\), consider a history consisting of a
single record \((x_0,f_0,g_0)\) with \(g_0\ne0\). In this case,
\eqref{eq:history-socp} reduces to \(0\le\lambda_0\le2\), so
\(\vartheta_{\mathcal H}=2\). By \eqref{eq:history-gap}, the incumbent satisfies
\[
 f(p_0)-f^\star\le\frac{LD_\star^2}{4}.
\]
Since \(\mathsf W_0(2)=\mathsf R(2)=4\), the final output step improves
this guarantee to
\[
 f(x_{\rm out})-f^\star\le\frac{LD_\star^2}{8},
\]
halving the bound without any additional oracle evaluations.

Let $\mathcal A_q(\mathcal H)$ consist of deterministic methods that receive
$\mathcal H$ and make at most $q$ further oracle calls.
Each query and the final output $x_{\rm out}^A(f)$ may be chosen anywhere
in $\R^n$ based on the inherited history and all preceding oracle responses.
The output need not be evaluated. Define the optimal guarantee coefficient by
\begin{equation}
 \mathsf{OutVal}_q(\mathcal H)
 :=\sup\left\{v>0:
 \begin{array}{l}
 \exists A\in\mathcal A_q(\mathcal H)\ \ \forall f\in\mathcal F_L(\mathcal H)\
 \ \forall x^\star\in\arg\min f,\\[3pt]
 \displaystyle f(x_{\rm out}^A(f))-f^\star\le\frac{LD_\star^2}{2v}
 \end{array}\right\}.
 \label{eq:output-value-definition}
\end{equation}
If $\vartheta_{\mathcal H}=+\infty$, returning $p_b$ gives
$\mathsf{OutVal}_q(\mathcal H)=+\infty$ by \Cref{cor:history-exact-solution}.

\medskip

Our main result, \Cref{thm:post-response-output}, shows that the terminal
coefficient \(\mathsf W_q(\vartheta_{\mathcal H})\) is attainable in every
dimension and optimal whenever \(\dim K_{\mathcal H}^{\perp}\ge q+1\).

\begin{theorem}[Optimal continuation from an arbitrary history]
\label{thm:post-response-output}
Suppose \(\vartheta_{\mathcal H}<+\infty\) and let \(q\ge0\) be an integer.

\textup{\textbf{Attainability.}} There exists a method
\(A\in\mathcal A_q(\mathcal H)\)
such that, for every \(f\in\mathcal F_L(\mathcal H)\) and every
\(x^\star\in\arg\min f\), its final output satisfies
\begin{equation}
 f(x_{\rm out}^{A}(f))-f^\star
 \le \frac{LD_\star^2}{2\mathsf W_q(\vartheta_{\mathcal H})}.
 \label{eq:continuation-guarantee}
\end{equation}

\textup{\textbf{Impossibility of improvement.}} If, in addition,
\begin{equation}
 \dim K_{\mathcal H}^{\perp}\ge q+1,
 \label{eq:output-dimension}
\end{equation}
then, for every method \(A\in\mathcal A_q(\mathcal H)\), there exist
an objective \(f\in\mathcal F_L(\mathcal H)\) and a minimizer
\(x^\star\in\arg\min f\), with \(x^\star\ne x_0\), such that
\begin{equation}
 f(x_{\rm out}^{A}(f))-f^\star
 \ge \frac{LD_\star^2}{2\mathsf W_q(\vartheta_{\mathcal H})}.
 \label{eq:continuation-lower-bound}
\end{equation}
Since \(x^\star\ne x_0\), this rules out every guarantee coefficient
\(v>\mathsf W_q(\vartheta_{\mathcal H})\).
Combining attainability and impossibility gives, under
\eqref{eq:output-dimension},
\begin{equation}
 \mathsf{OutVal}_q(\mathcal H)
 =\mathsf W_q(\vartheta_{\mathcal H})
 =\mathsf R\!\left(\mathsf P^q(\vartheta_{\mathcal H})\right).
 \label{eq:post-response-value}
\end{equation}
\end{theorem}

A simpler, explicit convergence estimate follows from
\eqref{eq:continuation-guarantee}. Indeed, iterating
$\sqrt{2\mathsf P(t)}=1+\sqrt{1+2t}\ge1+\sqrt{2t}$ and using
$\mathsf R(t)\ge t$ gives $2\mathsf W_q(t)\ge(q+\sqrt{2t})^2$.
Consequently,
\[
 f(x_{\rm out}^A(f))-f^\star
 \le \frac{LD_\star^2}{(q+\sqrt{2\vartheta_{\mathcal H}})^2}
 \le \frac{LD_\star^2}{(q+2)^2},
\]
where the last inequality follows from $\vartheta_{\mathcal H}\ge2$
by \Cref{prop:history-monotonicity}.

The dimension threshold in \eqref{eq:output-dimension} is sharp over
feasible histories.

\begin{proposition}[Sharpness of the dimension condition]
\label{prop:sharp-fixed-history}
For every pair of integers \(0\le d\le q\), there is a two-record history
in \(\R^{d+1}\) with \(\dim K_{\mathcal H}^{\perp}=d\) for which
\(
 \mathsf{OutVal}_q(\mathcal H)>\mathsf W_q(\vartheta_{\mathcal H}).
\)
On this history, \Cref{alg:ah-spgm} itself guarantees a coefficient
strictly larger than $\mathsf W_q(\vartheta_{\mathcal H})$.
\end{proposition}

\Cref{sec:attaining-continuation} proves \eqref{eq:continuation-guarantee}
and uses its equality conditions to prove \Cref{prop:sharp-fixed-history}.
For the matching lower bound, \Cref{sec:compatible-hard-instance} constructs
a hard instance preserving the inherited records. \Cref{sec:unrestricted-continuation}
adapts it to unrestricted queries and outputs.

\subsection{Attaining the Terminal Coefficient}
\label{sec:attaining-continuation}

The attainability guarantee \eqref{eq:continuation-guarantee} of
\Cref{thm:post-response-output} can be established by solving the SOCP
once and then applying the OGM updates (\Cref{cor:one-solve-initialization}).
We first introduce and analyze AH-SPGM (\Cref{alg:ah-spgm}), which solves
the SOCP again after each oracle response. We will show that if the current
history parameter is $t$, the enlarged history parameter is at least
$\mathsf P(t)$ and may be strictly larger.
AH-SPGM retains the query and output formulas of SPGM
\cite[Algorithm~2]{grimmer2026subgame}. It computes $p_b$,
$\vartheta_{\mathcal H}$ and $z_{\mathcal H}$ from the current first-order
records and $L$ alone via \eqref{eq:history-transform},
\eqref{eq:history-incumbent} and \eqref{eq:history-socp}--\eqref{eq:history-z}.

\begin{aonalgorithm}[Arbitrary-History SPGM (AH-SPGM)]
\label{alg:ah-spgm}
Given $\mathcal H$, $L$ and an integer $q\ge0$, perform the following
steps for $k=0,\ldots,q$.
\begin{enumerate}[leftmargin=2em]
 \item Find $p_b$ using \eqref{eq:history-transform} and
 \eqref{eq:history-incumbent}. Solve \eqref{eq:history-socp} for
 $t=\vartheta_{\mathcal H}$. If $t=+\infty$, return $p_b$.
 Otherwise, retain an optimal multiplier vector $\lambda^\star$.
 \item Use $\lambda^\star$ in \eqref{eq:history-z} to form $z_{\mathcal H}$.
 If $k=q$, exit the loop.
 \item Set $\delta=\mathsf P(t)-t$, query
 \begin{equation}
  y=\frac{tp_b+\delta z_{\mathcal H}}{\mathsf P(t)},
  \label{eq:ah-spgm-query}
 \end{equation}
 and append $(y,f(y),\nabla f(y))$ to $\mathcal H$.
\end{enumerate}
Using the final history, return without evaluation
\begin{equation}
 x_{\rm out}
 =\frac{t p_b+(\mathsf R(t)-t)z_{\mathcal H}}{\mathsf R(t)}.
 \label{eq:free-terminal-output}
\end{equation}
\end{aonalgorithm}

To analyze the query \eqref{eq:ah-spgm-query} and the output
\eqref{eq:free-terminal-output}, we track how much slack remains in
the potential inequality \eqref{eq:history-prerate-definition} as we
increase its coefficient. Fix $f\in\mathcal F_L(\mathcal H)$ and
$x^\star\in\arg\min f$, and define the \textit{potential slack}
\begin{equation}
 S(t,x,z)=\frac L2\bigl(D_\star^2-\norm{z-x^\star}^2\bigr)
          -t(F(x)-f^\star).
 \label{eq:generic-prerate-state}
\end{equation}
For $t=\vartheta_{\mathcal H}<\infty$, \Cref{thm:history-compression}
gives \eqref{eq:history-prerate-definition} with $z=z_{\mathcal H}$.
Since $F(x_b)=U$ by \eqref{eq:history-incumbent}, this inequality at
$(x^\star,f^\star)$ reads $S(t,x_b,z_{\mathcal H})\ge0$.

\Cref{lem:generic-ogm-continuation} gives the exact change in $S$ under
one OGM update. We will show that a query preserves nonnegativity of
$S$, while the output step yields enough slack to replace $F(y)$ by
$f(y)$ in the resulting bound.

\begin{lemma}[OGM potential update]
\label{lem:generic-ogm-continuation}
Given $x,z\in\R^n$, $t\ge0$ and $\delta>0$, set
\begin{equation}
 T=t+\delta,\quad y=\frac{t\mathsf T_L(x)+\delta z}{T},\quad
 h=\nabla f(y),\quad z_+=z-\delta h/L.
 \label{eq:generic-ogm-update}
\end{equation}
With $Q_{x,y}$ and $Q_{\star,y}$ defined by \eqref{eq:history-interpolation}
at $x,y,x^\star$, we have
\begin{equation}
 S(T,y,z_+)=S(t,x,z)+tQ_{x,y}+\delta Q_{\star,y}
                +\frac{2T-\delta^2}{2L}\norm{h}^2.
 \label{eq:generic-slack-update}
\end{equation}
If $S(t,x,z)\ge0$, the maps in \eqref{eq:ogm-maps} yield the following bounds.
\begin{enumerate}[label=\textup{(\roman*)},leftmargin=2.5em,nosep]
 \item \textup{Query.} If $T=\mathsf P(t)$, then $S(T,y,z_+)\ge0$.
 \item \textup{Output.} If $T=\mathsf R(t)$, then
 $T(f(y)-f^\star)\le LD_\star^2/2$.
\end{enumerate}
\end{lemma}

\begin{proof}
Following the proof of \cite[Lemma~4]{grimmer2026subgame}, we keep
$\delta$ arbitrary and retain the interpolation slacks to obtain an exact
identity, which we will use to characterize equality in
\eqref{eq:continuation-guarantee}.
Using $t\mathsf T_L(x)+\delta z=Ty$ and $\mathsf T_L(y)=y-h/L$ gives
\[
 tQ_{x,y}+\delta Q_{\star,y}
 =t(F(x)-f^\star)-T(F(y)-f^\star)
 +\delta\ip{h}{z-x^\star}-\frac{T}{L}\norm{h}^2.
\]
Expanding $\norm{z_+-x^\star}^2$ in \eqref{eq:generic-prerate-state}
and substituting proves \eqref{eq:generic-slack-update}.

Now suppose $S(t,x,z)\ge0$. Both interpolation slacks are nonnegative
by \eqref{eq:history-interpolation}. In case~(i), $\delta=T-t$ satisfies
$\delta^2=2T$ by \eqref{eq:ogm-maps}, so the gradient term in
\eqref{eq:generic-slack-update} vanishes and $S(T,y,z_+)\ge0$.
One call at $y$ supplies $h$ to form $z_+$ and $\mathsf T_L(y)$.

In case~(ii), $\delta^2=T$, so \eqref{eq:generic-slack-update} and
\eqref{eq:gradient-step-notation} give
\[
 S(T,y,z_+)\ge\frac{T}{2L}\norm{h}^2=T(f(y)-F(y)).
\]
Substituting \eqref{eq:generic-prerate-state} and dropping the
nonnegative term $L\norm{z_+-x^\star}^2/2$ yields
$T(f(y)-f^\star)\le LD_\star^2/2$. Here $h$ and $z_+$ enter only
the proof, so the method can return $y$ without evaluating it.
\end{proof}

Since $\mathsf T_L(x_b)=p_b$, applying \Cref{lem:generic-ogm-continuation}
at $(x,z)=(x_b,z_{\mathcal H})$ recovers the query \eqref{eq:ah-spgm-query}
and the output \eqref{eq:free-terminal-output}. By part~(i), one OGM
query raises the potential coefficient from $t$ to $\mathsf P(t)$.
We next show that reoptimizing the history SOCP guarantees at least
the same increase.

\begin{proposition}[One-step progress of AH-SPGM]
Let $t=\vartheta_{\mathcal H}<\infty$ and let $y$ be the query point
in \eqref{eq:ah-spgm-query}. Then the enlarged history
$\mathcal H^+=\mathcal H\cup\{(y,f(y),\nabla f(y))\}$ satisfies
$\vartheta_{\mathcal H^+}\ge\mathsf P(t)$.
\end{proposition}

\begin{proof}
Let $\lambda$ solve \eqref{eq:history-socp} for $\mathcal H$ and set
$z=z_{\mathcal H}$, $T=\mathsf P(t)$ and $\delta=T-t$.
For the query point $y$, write $h=\nabla f(y)$,
$p_y=y-h/L$, $\ell_y(u)=F(y)+\ip{h}{u-p_y}$ and $U^+=\min\{U,F(y)\}$.
Giving the new record weight $\delta$ yields the conic slack
\begin{align*}
 &\sum_i\lambda_i(\ell_i(x_0)-U^+)+\delta(\ell_y(x_0)-U^+)
 -\frac{\norm{L(x_0-z)+\delta h}^2}{2L}\\
 &\quad=t(U-U^+)+\delta(F(y)-U^+)+\delta\ip{h}{z-p_y}
 -\frac{\delta^2}{2L}\norm{h}^2\\
 &\quad=T(F(y)-U^+)+tQ_{b,y}\ge0 .
\end{align*}
The equalities use \eqref{eq:history-xi},
$\delta(z-p_y)=Th/L-t(p_b-p_y)$ and $\delta^2=2T$.
Both terms are nonnegative by \eqref{eq:history-interpolation} and the definition
of $U^+$. Thus $(\lambda,\delta)$ is feasible for $\mathcal H^+$ with
value $t+\delta=\mathsf P(t)$.
\end{proof}

We are now ready to prove \eqref{eq:continuation-guarantee} using the one-step bound and \Cref{lem:generic-ogm-continuation}\textup{(ii)}.

\paragraph{Attainability in \Cref{thm:post-response-output}.}
Write $\mathcal H_k$ for the history after $k$ calls, with $\mathcal H_0=\mathcal H$.
If any parameter is infinite, AH-SPGM returns a common minimizer by
\Cref{cor:history-exact-solution}. Otherwise, iterating the claim
and using monotonicity of $\mathsf P$ gives
\begin{equation}
 \vartheta_{\mathcal H_{k+1}}\ge\mathsf P(\vartheta_{\mathcal H_k})
 \quad(0\le k<q),\qquad
 \vartheta_{\mathcal H_q}\ge\mathsf P^q(\vartheta_{\mathcal H}).
 \label{eq:ah-spgm-progress}
\end{equation}
By \Cref{thm:history-compression}, $S(\vartheta_{\mathcal H_q},x_b,z_{\mathcal H_q})\ge0$.
Applying \Cref{lem:generic-ogm-continuation}\textup{(ii)} to the output
\eqref{eq:free-terminal-output} therefore gives
\[
 f(x_{\rm out})-f^\star
 \le\frac{LD_\star^2}{2\mathsf R(\vartheta_{\mathcal H_q})}
 \le\frac{LD_\star^2}{2\mathsf W_q(\vartheta_{\mathcal H})},
\]
where the second inequality follows from \eqref{eq:ah-spgm-progress},
monotonicity of $\mathsf R$, and \eqref{eq:output-value-map}.
This proves \eqref{eq:continuation-guarantee} in every dimension.

\begin{corollary}[Continuation from the initial history SOCP]
\label{cor:one-solve-initialization}
For finite $\vartheta_{\mathcal H}$, solve \eqref{eq:history-socp} once
and initialize $(x,z,t)=(x_b,z_{\mathcal H},\vartheta_{\mathcal H})$.
Apply \eqref{eq:generic-ogm-update} with $T=\mathsf P(t)$, replacing
$(x,z,t)$ by $(y,z_+,T)$ after each of $q$ calls. Then return $y$ from
\eqref{eq:generic-ogm-update} with $T=\mathsf R(t)$ without evaluation.
This method satisfies \eqref{eq:continuation-guarantee}.
\end{corollary}

\begin{proof}
\Cref{thm:history-compression} gives $S\ge0$ initially.
Part~(i) of \Cref{lem:generic-ogm-continuation} preserves $S\ge0$ through
$q$ calls, and part~(ii) gives the terminal coefficient
$\mathsf R(\mathsf P^q(\vartheta_{\mathcal H}))$.
\end{proof}

\paragraph{SOCP stopping criterion.}
Feasible points $\lambda$ in \eqref{eq:history-socp} and
$(\bar z,\bar\xi)$ in \eqref{eq:history-dual} give
$\underline t=\boldsymbol1^\top\lambda\le\vartheta_{\mathcal H}
\le\overline t=L\norm{x_0-\bar z}^2/(2\bar\xi)$.
For $\underline t>0$, the proof of \Cref{thm:history-compression} gives
$S(\underline t,x_b,x_0-L^{-1}\sum_i\lambda_i g_i)\ge0$.
Using this initialization in \Cref{cor:one-solve-initialization} gives
\begin{equation}
 f(x_{\rm out})-f^\star
 \le\frac{LD_\star^2}{2\mathsf W_q(\underline t)}
 \le\frac{\overline t}{\underline t}
     \frac{LD_\star^2}{2\mathsf W_q(\vartheta_{\mathcal H})},
 \label{eq:one-solve-guarantee}
\end{equation}
where the second inequality uses that $\mathsf W_q(t)/t$ is nonincreasing
for $t>0$. Indeed, $\mathsf W_q(0)\ge0$ and $\mathsf W_q$ is concave
as a composition of increasing concave maps.
For $\eta\ge0$, stopping at $\overline t/\underline t\le1+\eta$ limits
the loss in the bound to a factor $1+\eta$ for every $q$.

\paragraph{Equality conditions and dimension sharpness.}
To prove \Cref{prop:sharp-fixed-history}, we examine when AH-SPGM
attains equality in \eqref{eq:continuation-guarantee}.
Let $\lambda$ be optimal with $t=\vartheta_{\mathcal H}<\infty$
and $z=z_{\mathcal H}$. If the query \eqref{eq:ah-spgm-query} raises
the parameter to exactly $\mathsf P(t)$,
then $(\lambda,\delta)$ is optimal for $\delta=\mathsf P(t)-t$.
By \eqref{eq:history-z} and \eqref{eq:active-cut-condition}, all cuts with
$\lambda_i>0$ agree at $z_+=z-\delta\nabla f(y)/L$.

For the terminal output $y$ in \eqref{eq:free-terminal-output}, take any
$b$ with $F_b=U$ and set $T=\mathsf R(t)$, $\delta=T-t$, $h=\nabla f(y)$
and $z_+=z-\delta h/L$.
By \eqref{eq:history-xi} and the proof of \Cref{thm:history-compression},
$S(t,x_b,z)=\sum_i\lambda_i Q_{\star i}$. Thus \eqref{eq:generic-slack-update}
with $\delta^2=T$ gives
\begin{equation}
 \frac L2 D_\star^2-T(f(y)-f^\star)
 =\sum_i\lambda_i Q_{\star i}+tQ_{b,y}+\delta Q_{\star,y}
   +\frac L2\norm{z_+-x^\star}^2 .
 \label{eq:terminal-equality-slacks}
\end{equation}
All terms on the right are nonnegative, so equality in the terminal
bound forces $x^\star=z_+$
and $\ell_i(z_+)=f^\star$ whenever $\lambda_i>0$.
Thus in either equality case, cuts with positive weights agree at
$z_+$ and, by \eqref{eq:active-cut-condition}, at $z$. Subtracting gives
$\ip{g_i-g_j}{z_+-z}=0$. Since $z_+-z=-\delta\nabla f(y)/L$,
$\nabla f(y)\perp(g_i-g_j)$ whenever $\lambda_i,\lambda_j>0$.

\begin{proof}[Proof of \Cref{prop:sharp-fixed-history}]
Set \(L=1\) and fix a unit vector \(e\in\R^{d+1}\). At the points
\(\pm5e/4\), the objective \(f(x)=2\ip{e}{x}^2/5\) has value \(5/8\)
and gradients \(\pm e\). Order the records with \(x_0=-5e/4\) first.
Then $K_{\mathcal H}=\operatorname{span}\{e\}$,
$U=1/8$ and $\max_i\ell_i(x)=|\ip{e}{x}|-1/8$.
The primal multipliers \((35/16,15/16)\) and dual pair
\((z,\xi)=(0,1/4)\) are feasible with common value \(t_0=25/8\).

Run AH-SPGM on any compatible $f$, breaking ties arbitrarily since new
ties may arise in the limit. For $x^\star\in\arg\min f$, smoothness gives
$D_\star\ge\norm{g_0}=1$. Put $\rho(y)=2(f(y)-f^\star)/D_\star^2$.
We need only consider $\rho(x_{\rm out})>0$. Then all $q$ calls are
made and no query is stationary, since a stationary record makes
\eqref{eq:history-socp} unbounded. Write $t_k,z_k,\xi_k,U_k$ for the parameter,
aggregation point, dual margin and incumbent bound at $\mathcal H_k$.

Suppose first that $\rho(x_{\rm out})=1/\mathsf W_q(t_0)$.
Since $t_{k+1}\ge\mathsf P(t_k)$ and
$\rho(x_{\rm out})\le1/\mathsf R(t_q)$, strict monotonicity of
$\mathsf P$ and $\mathsf R$ forces equality at every step.
We may therefore keep the two initial positive
multipliers and append $\delta_k=\mathsf P(t_k)-t_k>0$ at query $k$.
Let $h_0,\ldots,h_{q-1}$ be the query gradients and
$h_q=\nabla f(x_{\rm out})$. By the preceding orthogonality condition,
each $h_k$ is orthogonal to all differences of earlier gradients
with positive weights. These include \(2e\) and \(h_j-e\)
for \(j<k\), so the \(h_k\) are pairwise orthogonal in \(e^\perp\).
The loss is positive, so all $q+1$ gradients are nonzero, including
the output gradient. This contradicts $\dim e^\perp=d\le q$.

We must also exclude a sequence of compatible objectives and minimizers
with $\rho(x_{\rm out})\to1/\mathsf W_q(t_0)$. Since
$\mathsf R(\mathsf P^q(t_0))\le\mathsf R(t_q)\le1/\rho(x_{\rm out})$,
we have $t_q\to\mathsf P^q(t_0)$. All earlier parameters and multiplier
sums are therefore bounded. Starting from the fixed records, the formula
$z_k=x_0-\sum_i\lambda_i g_i$, the query rule and Lipschitz continuity
of the gradient inductively bound all queries, outputs, gradients and
values. The initial cuts give $-1/8\le f^\star\le U=1/8$. Since
$\rho(x_{\rm out})$ has a positive limit, $D_\star$ is also bounded.

The dual margins stay positive in the limit. Indeed, $U_k\le U$ and
\eqref{eq:active-cut-condition} give $\ip{g_0}{x_0-z_k}\ge\ell_0(x_0)-U_k+\xi_k\ge1$.
Thus $\xi_k=\norm{x_0-z_k}^2/(2t_k)$ stays bounded away from zero.
Pass to a subsequence with convergent records (including output and
minimizer), convergent primal and dual solutions, and fixed incumbent
indices. These indices remain minimizing in the limit, possibly with
new ties. Since the limiting margins are positive, primal and dual
feasibility and equality of their objectives persist. By closedness of
\eqref{eq:history-interpolation} one objective realizes the limiting records.
This would give equality for admissible incumbents, a contradiction.
Hence $\sup\rho(x_{\rm out})<1/\mathsf W_q(t_0)$, so AH-SPGM guarantees
a coefficient strictly larger than $\mathsf W_q(t_0)$ in \eqref{eq:output-value-definition}.
\end{proof}

\subsection{A Compatible Hard Instance}
\label{sec:compatible-hard-instance}

In the proof of \Cref{prop:sharp-fixed-history}, equality required $q+1$
orthogonal directions. Under \eqref{eq:output-dimension}, we can choose
these directions in $K_{\mathcal H}^\perp$. For $\vartheta_{\mathcal H}<\infty$,
we use them to construct a compatible objective attaining equality in
\eqref{eq:continuation-guarantee} for the method of \Cref{cor:one-solve-initialization}.
We adapt the hard chain of \cite[Sections~4.2--4.3]{grimmer2026subgame}.

\paragraph{Construction.}
Let $K=K_{\mathcal H}$ and take the dual optimum $(z,\xi)$ from
\Cref{thm:history-dual}. Since $g_i\in K$, every inherited cut satisfies
$\ell_i(z+v)=\ell_i(z)\le U-\xi\le F_i$ for $v\in K^\perp$ by
\eqref{eq:history-dual}. Thus \Cref{prop:possible-minimizers} allows any
point in $z+K^\perp$ as a minimizer of value $U-\xi$. Set
\[
 \tau_0=\vartheta_{\mathcal H},\quad z_0=z,\quad
 \widetilde p_{-1}=p_b,\quad f_\star=U-\xi,\quad \gamma_0=\xi.
\]
At step $k$, $\gamma_k$ measures the gap between the current incumbent
bound and $f_\star$. We choose the new cut to equal $f_\star+\gamma_k$
at $\widetilde p_{k-1}$ and $f_\star$ at $z_{k+1}$. For $k=0,\ldots,q$, set
\begin{equation}
 \tau_{k+1}=
 \begin{cases}
 \mathsf P(\tau_k),&k<q,\\
 \mathsf R(\tau_k),&k=q,
 \end{cases}
 \quad \delta_k=\tau_{k+1}-\tau_k,\qquad
 \gamma_{k+1}=(1-1/\delta_k)\gamma_k.
 \label{eq:hard-chain-increments}
\end{equation}
Since $\delta_k>1$, the $\gamma_k$ are positive and strictly decreasing.
Choose mutually orthogonal $h_0,\ldots,h_q\in K^\perp$ and prescribe
\begin{equation}
 \norm{h_k}^2=L(\gamma_k-\gamma_{k+1})=L\gamma_k/\delta_k,
 \qquad \widetilde F_k=f_\star+\gamma_{k+1}.
 \label{eq:hard-gradient-norm}
\end{equation}
The update \eqref{eq:generic-ogm-update} now reads
\begin{equation}
 \widetilde y_k=\frac{\tau_k\widetilde p_{k-1}+\delta_k z_k}{\tau_{k+1}},
 \qquad \widetilde p_k=\widetilde y_k-h_k/L,\qquad
 z_{k+1}=z_k-\delta_k h_k/L .
 \label{eq:hard-chain-recursion}
\end{equation}
At $\widetilde y_k$ we prescribe gradient $h_k$ and value
$\widetilde f_k=\widetilde F_k+\norm{h_k}^2/(2L)$.
In \Cref{cor:one-solve-initialization}, $\widetilde y_0,\ldots,\widetilde y_{q-1}$
are the queries and $\widetilde y_q$ is the unevaluated output.
We prescribe $x_\star=z_{q+1}$ as a minimizer of value $f_\star$
and write $D_\star=\norm{x_0-x_\star}$.

\begin{lemma}[Scalar relations and terminal equality]
\label{lem:hard-chain-scalars}
For $0\le k\le q$ we have $\tau_{k+1}\gamma_{k+1}\ge\tau_k\gamma_k$, and
\begin{equation}
 \widetilde f_q-f_\star=\frac{LD_\star^2}{2\tau_{q+1}}
 =\frac{LD_\star^2}{2\mathsf W_q(\vartheta_{\mathcal H})}.
 \label{eq:hard-terminal-equality}
\end{equation}
\end{lemma}

\begin{proof}
By \eqref{eq:hard-chain-increments}, the increase in $\tau_k\gamma_k$
is $(\delta_k-\tau_{k+1}/\delta_k)\gamma_k$. This equals
$\delta_k\gamma_k/2$ for $k<q$ since $\delta_k^2=2\tau_{k+1}$,
and zero for $k=q$ since $\delta_q^2=\tau_{q+1}$.

Put $E_k=L\norm{x_0-z_k}^2/2$. By \eqref{eq:history-dual-identity},
$E_0=\tau_0\gamma_0$. By \eqref{eq:history-z} and \eqref{eq:hard-chain-recursion},
$z_k-x_0\in K+\operatorname{span}\{h_j:j<k\}$, so $h_k\perp(z_k-x_0)$.
Thus $E_{k+1}-E_k=\delta_k^2\norm{h_k}^2/(2L)=\delta_k\gamma_k/2$
by \eqref{eq:hard-gradient-norm}. The increments agree for $k<q$,
so $E_q=\tau_q\gamma_q$. At the output, \eqref{eq:hard-gradient-norm}
gives $\widetilde f_q-f_\star=(\gamma_q+\gamma_{q+1})/2$, whence
\[
 \frac L2 D_\star^2=E_{q+1}=(\tau_q+\delta_q/2)\gamma_q
 =\tau_{q+1}(\gamma_q+\gamma_{q+1})/2
 =\tau_{q+1}(\widetilde f_q-f_\star).
\]
Now $\tau_{q+1}=\mathsf R(\mathsf P^q(\tau_0))$ by \eqref{eq:hard-chain-increments}.
\end{proof}

We next verify that the chain is compatible with the inherited records.

\begin{lemma}[Interpolation of the enlarged history]
\label{lem:mixed-interpolation}
The inherited records, the chain records and $(x_\star,f_\star,0)$
satisfy all the interpolation inequalities \eqref{eq:history-interpolation}.
\end{lemma}

\begin{proof}
Let $i$ index any inherited or previously added record. Before step $k$,
assume these records interpolate, $\widetilde p_{k-1}$ is the incumbent
with bound $f_\star+\gamma_k$, and $\ell_i(z_k)\le f_\star$ for all $i$.
At $k=0$ this follows from feasibility of $\mathcal H$ and \eqref{eq:history-dual}.

By \eqref{eq:history-z} and \eqref{eq:hard-chain-recursion},
$\widetilde y_k$, $z_k$ and all earlier $p_i$ lie in
$x_0+K+\operatorname{span}\{h_j:j<k\}$. Thus $h_k$ is orthogonal to
their displacements from $x_0$, and \eqref{eq:hard-gradient-norm} gives
\begin{equation}
 \widetilde\ell_k(w)
 =\widetilde F_k+\ip{h_k}{w-\widetilde p_k}
 =f_\star+\gamma_k+\ip{h_k}{w-x_0}.
 \label{eq:hard-chain-cut}
\end{equation}
It satisfies $\widetilde\ell_k(p_i)=f_\star+\gamma_k\le F_i$ for every
earlier record and $\widetilde\ell_k(z_{k+1})=f_\star$ since
$\delta_k\norm{h_k}^2/L=\gamma_k$.
Conversely, each earlier gradient is orthogonal to $h_k$, so
$\ell_i(z_{k+1})=\ell_i(z_k)\le f_\star$ and
\[
 \ell_i(\widetilde p_k)
 =\frac{\tau_k\ell_i(\widetilde p_{k-1})+\delta_k\ell_i(z_k)}{\tau_{k+1}}
 \le f_\star+\frac{\tau_k}{\tau_{k+1}}\gamma_k
 \le f_\star+\gamma_{k+1}=\widetilde F_k
\]
by the induction hypothesis and \Cref{lem:hard-chain-scalars}, respectively.
This proves \eqref{eq:history-interpolation} in both directions.
Since $\gamma_{k+1}<\gamma_k$, $\widetilde p_k$ is the new incumbent.
At $x_\star=z_{q+1}$ we have $\ell_i(x_\star)\le f_\star<F_i$ for all
inherited and chain records, so the minimizer record also satisfies
\eqref{eq:history-interpolation}.
\end{proof}

Thus a single compatible objective attains equality in
\eqref{eq:continuation-guarantee} for the method of \Cref{cor:one-solve-initialization}.
An arbitrary method may query other points. To answer each query before
choosing all the directions, we use the canonical interpolant below.
Let $\mathcal I$ index the records of \Cref{lem:mixed-interpolation}, with
cuts $\ell_a$ and gradients $g_a$. For the probability simplex
$\Delta_{\mathcal I}$, set
\begin{equation}
  f_{\rm hard}(y)
  =\max_{\alpha\in\Delta_{\mathcal I}}
  \left\{
    \sum_a\alpha_a\ell_a(y)
    -\frac1{2L}\norm{\sum_a\alpha_a g_a}^2
  \right\}.
  \label{eq:canonical-hard-interpolant}
\end{equation}

Set $V=\operatorname{span}\{g_i:0\le i<m\}$,
$H_j=\operatorname{span}\{h_0,\ldots,h_j\}$ and $H_{-1}=\{0\}$.
Given $h_0,\ldots,h_j$, a \emph{completion} is any choice of mutually
orthogonal $h_{j+1},\ldots,h_q\in(K+H_j)^\perp$ satisfying \eqref{eq:hard-gradient-norm}.

\begin{lemma}[One-sided relative zero chain]
\label{lem:relative-zero-chain}
The canonical interpolant is convex and $L$-smooth and realizes all
prescribed records. For $0\le j\le q$, suppose
\[
 y\in x_0+K+H_j,\qquad \ip{h_j}{y-x_0}\ge0.
\]
Then every maximizer in \eqref{eq:canonical-hard-interpolant} assigns zero
weight to chain records with index \(r>j\). The value and gradient at \(y\) are
independent of the orientations of $h_{j+1},\ldots,h_q$, and
\(\nabla f_{\rm hard}(y)\in V+H_j\).
\end{lemma}

\begin{proof}
Convexity, smoothness, and interpolation follow from
\cite[Theorem~1]{drori2022oracle} with $\mu=0$ and \Cref{lem:mixed-interpolation}.
We adapt the zero-chain argument of \cite[Theorem~3]{drori2022oracle}
and \cite[Proposition~12]{grimmer2026subgame}.
Write $\alpha_k$ for the weight of chain record $k$.
Suppose a maximizer has $\alpha_r>0$ for some $r>j$.
By \eqref{eq:hard-chain-cut} and orthogonality, transferring weight
from $r$ to $j$ gives the directional derivative
\[
 \ip{h_j-h_r}{y-x_0}+\gamma_j-\gamma_r
 -\frac{\alpha_j\norm{h_j}^2}{L}+\frac{\alpha_r\norm{h_r}^2}{L}
 \ge \gamma_{j+1}-\gamma_r+\frac{\alpha_r\norm{h_r}^2}{L}>0.
\]
Here $h_r\perp K+H_j$, $\ip{h_j}{y-x_0}\ge0$ and
$\gamma_j-\alpha_j\norm{h_j}^2/L\ge\gamma_{j+1}\ge\gamma_r$ by
\eqref{eq:hard-gradient-norm}. A small transfer is feasible, contradicting maximality.

We may therefore restrict \eqref{eq:canonical-hard-interpolant} to the
inherited records, chain records $0,\ldots,j$ and the minimizer record.
Although $x_\star$ may depend on the remaining directions, its cut is
constant and its gradient is zero. Thus the restricted problem has the
same value and maximizers for every completion. For any such maximizer
$\alpha$, differentiability and Danskin's theorem give the same gradient
$\nabla f_{\rm hard}(y)=\sum_a\alpha_a g_a\in V+H_j$.
\end{proof}

\subsection{Unrestricted Queries and Outputs}
\label{sec:unrestricted-continuation}

To prove \eqref{eq:continuation-lower-bound}, we must compare an arbitrary
output $x_{\rm out}$ with the prescribed point $\widetilde y_q$ in
\eqref{eq:hard-terminal-equality}. We adapt Drori's choice of
directions~\cite{drori2017exact} using a resisting
oracle~\cite{carmon2020lower,carmon2017lower}. The oracle chooses $h_k$
after seeing the actual query $y_k$, which may differ from $\widetilde y_k$.
This leaves the direction of $h_q$ free until the method selects its output.

\begin{lemma}[Freedom to choose the terminal direction]
\label{lem:relative-resisting-oracle}
Assume $\vartheta_{\mathcal H}<\infty$ and \eqref{eq:output-dimension}.
For any deterministic method making $q$ further queries, we can choose
mutually orthogonal $h_0,\ldots,h_{q-1}\in K^\perp$ satisfying
\eqref{eq:hard-gradient-norm} so that every completion by $h_q$ gives
the same queries and oracle responses on \eqref{eq:canonical-hard-interpolant}.
\end{lemma}

\begin{proof}
After $k<q$ responses the method selects $y_k$. Set
\[
 s_k=\operatorname{Proj}_{(K+H_{k-1})^\perp}(y_k-x_0).
\]
For \(s_k\ne0\), choose \(h_k\) to be the positive multiple of \(s_k\)
with norm prescribed by \eqref{eq:hard-gradient-norm}. For \(s_k=0\),
choose any vector of that norm in \((K+H_{k-1})^\perp\).
By \eqref{eq:output-dimension}, this space has dimension at least
$q+1-k$, so a completion exists. In both cases,
\[
 y_k\in x_0+K+H_k,\qquad \ip{h_k}{y_k-x_0}=\ip{h_k}{s_k}\ge0.
\]
By \Cref{lem:relative-zero-chain}, every completion gives the same
$(f_{\rm hard}(y_k),\nabla f_{\rm hard}(y_k))$. Return this pair.
Each later choice preserves all earlier responses, so determinism
preserves the queries as well. After $q$ calls, at least one dimension
remains for $h_q$. For $q=0$, only the inherited records need to be
matched, as guaranteed by \Cref{lem:relative-zero-chain}.
\end{proof}

\begin{proof}[Proof of \Cref{thm:post-response-output}]
\emph{Attainability.} The updates in \Cref{sec:attaining-continuation}
establish \eqref{eq:continuation-guarantee}.

\emph{Impossibility of improvement.}
Fix any deterministic method with at most \(q\) additional evaluations.
If it stops early, retain its output and spend the remaining calls at $x_0$.
By \Cref{lem:relative-resisting-oracle}, the method receives the same
responses for every admissible $h_q$, so its output $x_{\rm out}$ is
independent of $h_q$. Choose the sign of $h_q$ so that
$\ip{h_q}{x_{\rm out}-x_0}\ge0$.

By \eqref{eq:hard-chain-recursion}, $\widetilde y_q-x_0\in K+H_{q-1}$.
Thus $\ip{h_q}{x_{\rm out}-\widetilde y_q}=\ip{h_q}{x_{\rm out}-x_0}\ge0$.
The resulting compatible interpolant has minimizer $x_\star=z_{q+1}$
and gradient $h_q$ at $\widetilde y_q$ by \Cref{lem:relative-zero-chain}.
Convexity at $\widetilde y_q$ and \eqref{eq:hard-terminal-equality} give
\[
 f_{\rm hard}(x_{\rm out})-f_\star
 \ge \widetilde f_q-f_\star+\ip{h_q}{x_{\rm out}-\widetilde y_q}
 \ge \widetilde f_q-f_\star
 =\frac{LD_\star^2}{2\mathsf W_q(\vartheta_{\mathcal H})}.
\]
Since \(x_\star-z\in K^\perp\) and \(z-x_0\in K\),
$D_\star^2\ge\norm{x_0-z}^2>0$ by \eqref{eq:history-dual-identity}.
This proves \eqref{eq:continuation-lower-bound} for every deterministic
method and hence \eqref{eq:post-response-value}.
\end{proof}

For $q\ge1$, if the method must return its $q$th query, the optimal
coefficient is $\mathsf{OutVal}_{q-1}(\mathcal H)$. The final response
cannot affect that query. Conversely, any output based on at most $q-1$
calls can serve as the $q$th query by repeating $x_0$ beforehand as needed.

\paragraph{Subgame perfection.}
After $k$ calls, AH-SPGM recomputes its state from $\mathcal H_k$
with $q-k$ calls remaining. Whenever it makes a further query, both
$p_b$ and $z_{\mathcal H_k}$ lie in $x_0+K_{\mathcal H_k}$ by
\eqref{eq:history-transform} and \eqref{eq:history-z}. Hence the query
\eqref{eq:ah-spgm-query} lies in that space and only its gradient
can enlarge the span. Thus \eqref{eq:output-dimension} implies
$\dim K_{\mathcal H_k}^\perp\ge q+1-k$, so AH-SPGM remains optimal
along its own trajectories by \Cref{thm:post-response-output}.

A policy is \emph{subgame perfect} if it attains
$\mathsf{OutVal}_{q-k}(\mathcal H_k)$ after every feasible extension
by $k\le q$ records with $x_0$ fixed, even if another method selected the queries.
For such extensions, both the query displacement and the gradient can
enlarge the span. The stronger initial condition
$\dim K_{\mathcal H}^{\perp}\ge2q+1$ therefore gives
\[
\dim K_{\mathcal H_k}^{\perp}
\ge 2(q-k)+1\ge(q-k)+1.
\]
Hence AH-SPGM is subgame perfect by \Cref{thm:post-response-output},
with exact termination for an infinite parameter.

With only $2q$ directions, a $q$-record extension can exhaust them all.
The next result shows that AH-SPGM with rule \eqref{eq:history-incumbent}
can then be suboptimal.

\begin{proposition}[Sharpness for arbitrary extensions]
\label{prop:sharp-extensions}
For every \(q\ge1\) there is a history \(\mathcal H_0\) with
\(\dim K_{\mathcal H_0}^\perp=2q\) and a feasible \(q\)-record extension
\(\mathcal H_q\) such that
\(\mathsf{OutVal}_0(\mathcal H_q)>\mathsf R(\vartheta_{\mathcal H_q})\).
At this extension, averaging the terminal outputs for all tied incumbents
strictly improves the worst-case guarantee of AH-SPGM with rule \eqref{eq:history-incumbent}.
\end{proposition}

\begin{proof}
Set \(L=1\) and use an orthonormal basis \(e_0,\ldots,e_q,u_1,\ldots,u_q\)
of \(\R^{2q+1}\). Set \(\epsilon=1/(8q)\), \(v=\epsilon\sum_{j=1}^q e_j\),
and specify all records by their transformed data, with \(F_i=0\).
The initial records, in the order \(+,-\), and the additional records are
\[
 p_\pm=\pm e_0/2+v,\quad g_\pm=\pm e_0,\qquad
 p_j=e_j/2+u_j,\quad g_j=e_j\quad(1\le j\le q).
\]
By \eqref{eq:history-transform}, $x_i=p_i+g_i$ and $f_i=1/2$.
Thus $w=x_0=3e_0/2+v$ and $K_{\mathcal H_0}=\operatorname{span}\{e_0\}$.
The enlarged gradient span is $V=\operatorname{span}\{e_0,\ldots,e_q\}$.
Since $x_j-w-u_j\in V$ for $1\le j\le q$, $K_{\mathcal H_q}=\R^{2q+1}$.
The records satisfy \eqref{eq:history-interpolation} since
$\ip{g_i}{p_j}\le\ip{g_i}{p_i}=1/2$ for all $i,j$.
The minimizer record $(0,-1/2,0)$ gives $Q_{\star i}=0$ and
$Q_{i\star}=1/2$, proving feasibility.

At \(\mathcal H_q\), \(U=0\) and \(\ell_i(x)=\ip{g_i}{x}-1/2\).
The dual pair \((z,\xi)=(0,1/2)\) has value \(t=\norm{w}^2\).
Set \(\lambda_j=\epsilon\) and \(\lambda_\pm=(t-q\epsilon\pm3/2)/2\).
These weights are positive, sum to \(t\), and give
\(\sum_i\lambda_i g_i=w\) and \(\sum_i\lambda_i r_i=t/2\).
Thus both programs attain \(t=\vartheta_{\mathcal H_q}\).

Set $T=\mathsf R(t)$ and $\delta=T-t$, so $\delta^2=T$.
All records tie at $F_i=U$. Since $z=0$, choosing incumbent $i$ in
\eqref{eq:free-terminal-output} gives $y_i=tp_i/T$. We compare the output
$y_+$ selected by \eqref{eq:history-incumbent} with the average
$\overline y=(q+2)^{-1}\sum_i y_i$.

For any compatible $f$ and minimizer $x^\star$, smoothness gives
$D_\star\ge\norm{g_+}=1$. Put $\rho(y)=2(f(y)-f^\star)/D_\star^2$.
By \eqref{eq:terminal-equality-slacks}, each $\rho(y_i)\le1/T$.
Convexity gives $\rho(\overline y)\le1/T$, with equality only if
every $y_i$ attains the bound for this same $f$ and $x^\star$.
Then \eqref{eq:terminal-equality-slacks} forces a common gradient
$h=-x^\star/\delta$. Since all multipliers are positive, the argument
following \eqref{eq:terminal-equality-slacks} gives $h\perp(g_i-g_j)$ for
all $i,j$. These differences include $2e_0$ and
$e_j-e_0$, so $h\perp V$. Since $f(y_i)=f(y_j)$, convexity in both
directions gives $\ip{h}{y_i-y_j}=0$. Hence $h\perp(p_j-p_+)$ and,
as $p_j-p_+-u_j\in V$, also $h\perp u_j$ for each $j$. Thus $h=0$,
contradicting positive loss.

This strict inequality is uniform. If $\rho(\overline y)\to1/T$
along a sequence, smoothness and the fixed initial records bound the
values and gradients at $y_i$ and $\overline y$. Since the initial cuts give
$-1/2\le f^\star\le0$, the positive limit also bounds $D_\star$.
As $D_\star\ge1$, a convergent subsequence of these records and the
minimizer would yield equality by closedness of \eqref{eq:history-interpolation},
a contradiction. Hence $\sup_{f,x^\star}\rho(\overline y)<1/T$.

It remains to attain $\rho(y_+)=1/T$. Set $s=\xi/\delta$ and
$h=-\sqrt{s}\,u_1$. At $y=y_+$ prescribe gradient $h$ and transformed
value $-s$, and take $x^\star=-\delta h$ with value $-\xi$ and gradient zero.
Since $h\perp V$ and $y\in V$, the new cut is $\ell_y(x)=\ip{h}{x}$.
Using $\xi-s=\xi t/T$ and $\ip{g_i}{p_+}\le\xi$ gives
\[
 Q_{i,y}=-\ip{h}{p_i}\ge0,\qquad Q_{y,i}=\xi-s-\ip{g_i}{y}\ge0 .
\]
The remaining slacks are \(Q_{\star i}=Q_{\star,y}=0\),
\(Q_{i\star}=\xi\), and \(Q_{y,\star}=\xi-s\ge0\).
Thus \eqref{eq:history-interpolation} gives a compatible objective with
$f(y_+)=-s/2$ and $D_\star^2=\norm{w+\delta h}^2=t+\delta\xi$.
Since $\xi=1/2$ and $T=\delta^2=t+\delta$,
\[
 \rho(y_+)=\frac{2\xi-s}{t+\delta\xi}=\frac1T.
\]
Thus AH-SPGM guarantees exactly $T$, whereas $\overline y$ guarantees
a larger coefficient. Hence $\mathsf{OutVal}_0(\mathcal H_q)>T$.
\end{proof}

\section{Acquiring and Retaining First-Order Information}
\label{sec:information-value}

For a fixed reference point $x_0$ and a fixed number of remaining calls,
a larger history parameter improves the bound in \eqref{eq:continuation-guarantee}.
We first determine how large a parameter a method can guarantee with
$c$ additional evaluations. This gives a benchmark for assessing a batch
of records acquired at the same cost. We then examine how the value of
one record depends on which other records are available.

\subsection{The Benchmark for Additional Evaluations}

Let $c\ge1$ be an integer. An acquisition policy $\pi$ makes $c$
additional first-order queries to a fixed $f\in\mathcal F_L(\mathcal H)$. Each query
may be chosen anywhere in $\R^n$ based on $\mathcal H$ and all preceding
responses. Write $\mathcal H_c^\pi(f)$ for the enlarged history, retaining
the reference point $x_0$. We measure a policy by the history parameter
it guarantees in the worst case. Taking the supremum over deterministic
policies gives the \emph{acquisition benchmark}
\begin{equation}
 \mathsf A_c(\mathcal H)
 =\sup_\pi\inf_{f\in\mathcal F_L(\mathcal H)}
 \vartheta_{\mathcal H_c^\pi(f)}.
 \label{eq:acquisition-value}
\end{equation}
If a policy identifies a common minimizer early, it may spend the
remaining calls there. The next theorem shows that the queries of
AH-SPGM are optimal even when the sole objective is to increase the
history parameter.

\begin{theorem}[Optimal acquisition of standard first-order records]
\label{thm:standard-acquisition}
Suppose $\vartheta_{\mathcal H}<+\infty$ and let $c\ge1$ be an integer.
If $\dim K_{\mathcal H}^{\perp}\ge c+1$, then
\begin{equation}
 \mathsf A_c(\mathcal H)
 =\mathsf P^c(\vartheta_{\mathcal H}).
 \label{eq:optimal-acquisition}
\end{equation}
Repeated nonterminal AH-SPGM queries attain this value.
\end{theorem}

\begin{proof}
By \eqref{eq:ah-spgm-progress}, AH-SPGM guarantees
$\vartheta_{\mathcal H_c}\ge\mathsf P^c(\vartheta_{\mathcal H})$.
If the parameter becomes infinite, it remains so by
\Cref{prop:history-monotonicity}. This proves the lower bound in
\eqref{eq:optimal-acquisition}.

For the reverse bound, fix a deterministic policy $\pi$ and set
$a_\pi=\inf_{f\in\mathcal F_L(\mathcal H)}\vartheta_{\mathcal H_c^\pi(f)}$.
After the $c$ queries, apply the output step \eqref{eq:free-terminal-output}
to the enlarged history, returning $p_b$ if its parameter is infinite.
The output guarantee in \Cref{sec:attaining-continuation} and monotonicity
of $\mathsf R$ give a terminal coefficient of at least $\mathsf R(a_\pi)$
without another call. Applying
\Cref{thm:post-response-output} to the \emph{initial} history gives
\[
 \mathsf R(a_\pi)\le\mathsf{OutVal}_c(\mathcal H)
 =\mathsf W_c(\vartheta_{\mathcal H})
 =\mathsf R\bigl(\mathsf P^c(\vartheta_{\mathcal H})\bigr).
\]
Since $\mathsf R$ is strictly increasing,
$a_\pi\le\mathsf P^c(\vartheta_{\mathcal H})$ for every $\pi$.
Taking the supremum in \eqref{eq:acquisition-value} proves the reverse bound.
\end{proof}

\paragraph{Assessing a realized batch.}
Suppose we acquire a batch $\mathcal S=(s_1,\ldots,s_c)$ at the cost
of $c$ first-order evaluations. We can now compare the resulting
parameter with the worst-case guarantee in \eqref{eq:optimal-acquisition}.
For $\vartheta_{\mathcal H}<\infty$ and feasible $\mathcal H\cup\mathcal S$,
define the \emph{signed oracle-budget gain} by
\begin{equation}
 G_c(\mathcal S\mid\mathcal H)
 =\vartheta_{\mathcal H\cup\mathcal S}
  -\mathsf P^c(\vartheta_{\mathcal H}).
 \label{eq:oracle-budget-gain}
\end{equation}
Suppose $r\ge0$ calls remain after acquisition. Since
$\mathsf W_{r+c}=\mathsf W_r\circ\mathsf P^c$ and $\mathsf W_r$ is
strictly increasing,
\[
 G_c(\mathcal S\mid\mathcal H)>0
 \quad\Longleftrightarrow\quad
 \mathsf W_r(\vartheta_{\mathcal H\cup\mathcal S})
 >
 \mathsf W_{r+c}(\vartheta_{\mathcal H}).
\]
Thus a positive gain means that the batch followed by $r$ calls improves
on the bound for $r+c$ calls from $\mathcal H$. By
\Cref{thm:post-response-output}, both coefficients are optimal when
$\dim K_{\mathcal H}^{\perp}\ge r+c+1$ and
$\dim K_{\mathcal H\cup\mathcal S}^{\perp}\ge r+1$.

More generally, for any integer $s\ge0$, if
$\vartheta_{\mathcal H\cup\mathcal S}
\ge\mathsf P^{c+s}(\vartheta_{\mathcal H})$,
then
\begin{equation}
 \mathsf W_r(\vartheta_{\mathcal H\cup\mathcal S})
 \ge
 \mathsf W_{r+c+s}(\vartheta_{\mathcal H}).
 \label{eq:acquisition-evaluation-saving}
\end{equation}
Thus $c+r$ evaluations suffice to match or improve the bound
\eqref{eq:continuation-guarantee} for $c+r+s$ calls from $\mathcal H$,
a saving of at least $s$ calls in this comparison.
Both coefficients are optimal when
\(\dim K_{\mathcal H}^{\perp}\ge r+c+s+1\) and
\(\dim K_{\mathcal H\cup\mathcal S}^{\perp}\ge r+1\).

These comparisons concern a realized batch. When
$\dim K_{\mathcal H}^\perp\ge c+1$, \Cref{thm:standard-acquisition}
implies that the worst-case signed gain of every deterministic policy
is at most zero. As \Cref{thm:unbounded-complementarity} will show,
a particular batch can nevertheless have arbitrarily large positive gain.

\paragraph{Dependence on the remaining budget.}
For a fixed batch with finite enlarged parameter, the relative
difference between the two bounds at equal cost vanishes as the
remaining budget grows. Indeed, for fixed finite $t\ge0$, set
$u_q=\sqrt{2\mathsf P^q(t)}$.
By \eqref{eq:ogm-maps}, \(u_{q+1}=1+\sqrt{1+u_q^2}\), so
\(u_q\to\infty\) and \(u_{q+1}-u_q\to1\). Hence \(u_q/q\to1\).
Since \(\mathsf R(t)/t\to1\) as \(t\to\infty\), this gives
$\mathsf W_q(t)\sim q^2/2$ as $q\to\infty$. Hence, for fixed $c$,
$\mathsf W_r(\vartheta_{\mathcal H\cup\mathcal S})/
\mathsf W_{r+c}(\vartheta_{\mathcal H})\to1$ as $r\to\infty$.
This compares the bounds in \eqref{eq:continuation-guarantee} in any dimension.

\subsection{Complementarity of First-Order Records}

Once records have been acquired, we can assess their contribution
without charging for the calls that produced them.
For $\vartheta_{\mathcal H}<\infty$, define
the \emph{marginal value} of a feasible batch $\mathcal S$ by
\[
 \vartheta_{\mathcal H\cup\mathcal S}-\vartheta_{\mathcal H}.
\]
This quantity is nonnegative by \Cref{prop:history-monotonicity}, even
when the signed gain in \eqref{eq:oracle-budget-gain} is negative.
We first characterize when the marginal value is zero using only the
incumbent bound and the dual optimum of the original history.

\begin{proposition}[Test for zero marginal value]
\label{prop:exact-marginal-test}
Let \(t=\vartheta_{\mathcal H}<+\infty\), and let \(\mathcal S\) contain
new records indexed by \(J\). Suppose \(\mathcal H\cup\mathcal S\) is feasible,
and set $U^+=\min(\{U\}\cup\{F_s:s\in J\})$. Then
\begin{equation}
 \vartheta_{\mathcal H\cup\mathcal S}=t
 \quad\Longleftrightarrow\quad
 U^+=U
 \quad\text{and}\quad
 \ell_s(z_{\mathcal H})\le U-\xi_{\mathcal H}\quad(s\in J).
 \label{eq:exact-marginal-test}
\end{equation}
In particular, if each record alone has zero marginal value, then the
whole batch has zero marginal value.
\end{proposition}

\begin{proof}
Suppose $\vartheta_{\mathcal H\cup\mathcal S}=t$. By
\eqref{eq:incumbent-acquisition}, any decrease in $U$ would strictly
increase the parameter, so $U^+=U$. The enlarged dual
\eqref{eq:history-dual} therefore adds only the new cut constraints.
Its optimum is feasible for the original dual with value $t$ and hence,
by uniqueness in \Cref{thm:history-dual}, equals
$(z_{\mathcal H},\xi_{\mathcal H})$. This pair must satisfy every new cut.

Conversely, the conditions on the right of \eqref{eq:exact-marginal-test}
keep the original dual optimum feasible. Weak duality gives
$\vartheta_{\mathcal H\cup\mathcal S}\le t$, and
\Cref{prop:history-monotonicity} gives the reverse inequality.
The same test applies to each record separately, so if every record
passes it, the entire batch does as well.
\end{proof}

The conclusion of \Cref{prop:exact-marginal-test} depends on the
individual marginal values being exactly zero. The next theorem
constructs two records whose individual marginal values are arbitrarily
small and positive, yet whose joint value is arbitrarily large.

\begin{theorem}[Unbounded batch complementarity with nonoptimal incumbents]
\label{thm:unbounded-complementarity}
For every $n\ge4$, $\varepsilon,C>0$, and
$\mu\in(0,1)$, there exists a $1$-smooth,
$\mu$-strongly convex quadratic on $\R^n$
admitting a singleton history $\mathcal H_0$
and two records $s_+,s_-$ such that
\begin{align}
 0<&\ \vartheta_{\mathcal H_0\cup\{s_\pm\}}
       -\vartheta_{\mathcal H_0}\le\varepsilon,
 \label{eq:small-singleton-gain}\\
 &\vartheta_{\mathcal H_0\cup\{s_\pm\}}
       <\mathsf P(\vartheta_{\mathcal H_0}),
 \label{eq:singleton-not-profitable}\\
 &\vartheta_{\mathcal H_0\cup\{s_+,s_-\}}
       -\mathsf P^2(\vartheta_{\mathcal H_0})\ge C.
 \label{eq:large-pair-gain}
\end{align}
For each of the four histories $\mathcal H$, the parameter computed over
$\mathcal F_1(\mathcal H)$ is finite and the incumbent $p_b$ is nonoptimal
for the generating quadratic. Only this quadratic is required to be
strongly convex.
\end{theorem}

\begin{proof}
We use two records with opposite $e_2$ components. A large component
limits the contribution of either record alone, while equal weights
cancel it in the joint SOCP. Let
\(
 \bar\varepsilon=\min\{\varepsilon,1\},
 \kappa=\mathsf P^2(2),
\)
and choose
\[
 \delta=\frac{\min\{\bar\varepsilon,1-\mu\}}{16},
 \quad
 \alpha=1-\delta,
 \quad
 a=\frac{2}{C+\kappa},
 \quad
 B=\sqrt{\frac{2}{\bar\varepsilon}}.
\]
Then $0<\delta\le1/16$, $\alpha\ge\mu$, $0<a<1$, and $B\ge1$.

Take the quadratic
\[
 f(x)=\frac12\left(
 \alpha x_1^2+\sum_{i=2}^n x_i^2
 \right),
 \qquad x_0=e_1,
\]
whose Hessian has eigenvalues $\alpha$ and $1$.
Use the record at $x_0$ for $\mathcal H_0$ and take $s_\pm$ at
$y_\pm=ae_1\pm Be_2$.
Their transformed data are
\[
\begin{array}{lll}
 g_0=\alpha e_1,
 &p_0=\delta e_1,
 &F_0=U_0=\alpha\delta/2,\\
 g_\pm=\alpha a e_1\pm Be_2,
 &p_\pm=\delta a e_1,
 &F_\pm=U^+=a^2U_0.
\end{array}
\]
Since $g_0\ne0$, \eqref{eq:history-socp} gives $\vartheta_{\mathcal H_0}=2$.
For all four histories the incumbent bound is at least $a^2U_0>0$.
Evaluating \eqref{eq:history-prerate-definition} at the minimizer--value
pair $(0,0)$ therefore bounds every feasible coefficient by $1/(2a^2U_0)$.

\emph{Individual gains.}
The singleton dual optimum has $z_{\mathcal H_0}=(1-2\alpha)e_1$
and $\xi_{\mathcal H_0}=\alpha^2$ by \eqref{eq:history-z} and
\eqref{eq:history-dual-identity}. To keep the original cut tight after
the incumbent bound decreases, reduce the margin to
\[
 \xi_s=\alpha^2-U_0(1-a^2)
      =\alpha^2(1-\beta)>0,
 \qquad
 \beta=\frac{\delta(1-a^2)}{2\alpha}
      \le\frac1{30}.
\]
For each sign, shift the dual point along $e_2$ to satisfy the new cut
without changing the original one. Specifically, take
$z_\pm=(1-2\alpha)e_1\mp(\xi_s/B)e_2$.
The affine cuts satisfy
\(
 \ell_0(z_\pm)=U_0-\alpha^2=U^+-\xi_s
\)
and
\[
 \ell_\pm(z_\pm)
 =U^+-\xi_s+
   \alpha a(1-2\alpha-\delta a)
 \le U^+-\xi_s,
\]
since $1-2\alpha-\delta a<0$.
Thus $(z_\pm,\xi_s)$ is feasible in \eqref{eq:history-dual}, giving
\[
 \vartheta_{\mathcal H_0\cup\{s_\pm\}}
 \le \frac{4\alpha^2+\xi_s^2/B^2}{2\xi_s}
 =\frac{2}{1-\beta}+\frac{\xi_s}{2B^2}
 \le 2+4\delta+\frac1{2B^2}
 \le 2+\frac{\bar\varepsilon}{2}.
\]
Here $\beta\le\delta\le1/16$, $(1-\beta)^{-1}\le1+2\beta$ and
$\xi_s\le1$. Since $U^+<U_0$, \eqref{eq:incumbent-acquisition} gives
strict positivity in \eqref{eq:small-singleton-gain}.
Finally, $2+\bar\varepsilon/2<\mathsf P(2)$ proves \eqref{eq:singleton-not-profitable}.

\emph{Joint gain.}
Set $\rho=1-\delta a$. Consider the primal
multipliers and dual candidate
\[
 \lambda_0=0,\qquad
 \lambda_+=\lambda_-=\frac{\rho}{\alpha a},
 \qquad
 z=(1-2\rho)e_1,\qquad
 \xi_p=\alpha a\rho.
\]
The $e_2$ components cancel, so $\sum_i\lambda_i g_i=2\rho e_1$.
Since $r_\pm=\alpha a\rho$ by \eqref{eq:history-ri}, the conic
constraint holds with equality,
\[
 \sum_i\lambda_i r_i
 =2\rho^2
 =\frac12\left\|\sum_i\lambda_i g_i\right\|^2.
\]
The dual inequalities also hold, since
\[
 \ell_\pm(z)=U^+-\xi_p,
 \qquad
 U^+-\xi_p-\ell_0(z)
 =\alpha(1-a)
 \left(1+\frac{\delta}{2}(1-3a)\right)>0.
\]
The primal and dual objectives both equal
$2\rho/(\alpha a)$. Thus
\begin{equation}
 \vartheta_{\mathcal H_0\cup\{s_+,s_-\}}
 =\frac{2(1-\delta a)}{\alpha a}
 \ge\frac2a=C+\kappa,
 \label{eq:complementarity-exact-values}
\end{equation}
where the inequality uses
$1-\delta a\ge\alpha$.
This proves \eqref{eq:large-pair-gain}.

\emph{Nonoptimal incumbents.}
The initial incumbent is $p_0=\delta e_1$.
Since $F_\pm<U_0$, the incumbent after
either or both additions is
$p_\pm=\delta a e_1$. Hence $f(p_0)=\alpha\delta^2/2>0$ and
$f(p_\pm)=\alpha\delta^2a^2/2>0$, while $\min f=0$.
\end{proof}

Since $K_{\mathcal H_0}=\operatorname{span}\{e_1\}$ and $n\ge4$,
\Cref{thm:standard-acquisition} identifies $\mathsf P(2)$ and
$\mathsf P^2(2)$ as the exact one- and two-call benchmarks.
In the notation of \eqref{eq:oracle-budget-gain},
\eqref{eq:singleton-not-profitable} and \eqref{eq:large-pair-gain} give
$G_1(\{s_\pm\}\mid\mathcal H_0)<0$ and
$G_2(\{s_+,s_-\}\mid\mathcal H_0)\ge C$.
Because $p_+=p_-$, adding the second record leaves the incumbent and its
objective gap on the generating quadratic unchanged. The improvement
in the conditional guarantee comes from using both gradients in
\eqref{eq:history-socp}.

Letting $\varepsilon\downarrow0$ and $C\to\infty$ sends the condition
number $1/\alpha$ of the generating quadratic to one. Both individual
marginal values tend to zero while their joint value diverges.
In particular, the history parameter violates the submodularity inequality
\[
 \vartheta_{\mathcal H_0\cup\{s_+,s_-\}}-\vartheta_{\mathcal H_0}
 \le\sum_{\sigma\in\{+,-\}}
 \bigl(\vartheta_{\mathcal H_0\cup\{s_\sigma\}}
       -\vartheta_{\mathcal H_0}\bigr).
\]
No universal constant multiplying the right-hand side can restore this
inequality.

\subsection{The Cost of Discarding a Record}

By \Cref{prop:exact-marginal-test}, we can recognize a record that adds
no value to the current history. Can we safely discard it?
The next result shows that a single later observation can make the
discarded record arbitrarily valuable, even when its cut was strictly
inactive at the dual optimum and all records are uniformly bounded.

\begin{theorem}[Unsafe deletion of strictly inactive records]
\label{thm:no-threshold-deletion}
For every $C>0$ and $n\ge2$, there exists a $1$-smooth, strongly convex
quadratic on $\R^n$ generating a singleton history $\mathcal H_0$ with
incumbent bound $U$ and two further records $s,t$ such that
\[
\begin{aligned}
\vartheta_{\mathcal H_0\cup\{s\}}
   &=\vartheta_{\mathcal H_0}=2,
& \lambda_s^\star&=0,\\
\ell_s(z_{\mathcal H_0})
   &\le U-\xi_{\mathcal H_0}-\frac{9}{100},
&
\vartheta_{\mathcal H_0\cup\{s,t\}}
-\vartheta_{\mathcal H_0\cup\{t\}}
   &\ge C.
\end{aligned}
\]
Here $\lambda_s^\star$ is the weight of $s$ in the unique optimal
multiplier vector for $\mathcal H_0\cup\{s\}$. Adding $s$ to $\mathcal H_0$
leaves $(p_b,z_{\mathcal H},\vartheta_{\mathcal H})$ unchanged.
All four histories have finite parameters and the same incumbent,
which is nonoptimal for the generating quadratic.

Moreover, all query and gradient norms are at most $\sqrt2$,
function values belong to $[0,1]$, and displacements from $x_0$
have norm at most $\sqrt5$, independently of $C$.
\end{theorem}

\begin{proof}
We choose $s$ and $t$ so that their gradients nearly cancel.
Without $s$, the component of $g_t$ orthogonal to $g_0$ will bound the
weight that $t$ can receive. Fix $\sigma=1/10$, $\beta=1/2$, and set
\[
M=1+\sqrt{1+\left(\frac{2+\sigma}{\beta}\right)^2}.
\]
Choose
\[
0<\varepsilon<
\min\left\{\frac1{10},\frac3{C+M}\right\},
\qquad
\delta=\frac{\varepsilon}{12},
\qquad
\alpha=1-\delta.
\]
Consider
\[
f(x)=\frac12\left[
\alpha(x_1^2+x_2^2)+\sum_{j=3}^n x_j^2
\right],
\qquad x_0=e_1,
\]
where the sum is empty when $n=2$.
Let $\mathcal H_0$ contain the record at $y_0=x_0$, and take
the additional records at
\[
y_s=(1+\sigma)e_1+\beta e_2,
\qquad
y_t=(-1-\sigma+\varepsilon)e_1-\beta e_2.
\]
For $i\in\{0,s,t\}$, the transformed data are
\[
g_i=\alpha y_i,\qquad
p_i=\delta y_i,\qquad
F_i=\frac{\alpha\delta}{2}\norm{y_i}^2.
\]
Since $\norm{y_s},\norm{y_t}>1$, all four histories have the same
unique incumbent $p_b=\delta e_1$ and upper bound $U=\alpha\delta/2$.
Thus $f(p_b)=\alpha\delta^2/2>0=\min f$.
Evaluating \eqref{eq:history-prerate-definition} at $(0,0)$ gives
$\vartheta_{\mathcal H}\le(2U)^{-1}<+\infty$
for each history. By \eqref{eq:history-ri}, the conic coefficients are
\[
r_i=\alpha(y_i)_1
-\frac{\alpha\delta}{2}\bigl(\norm{y_i}^2+1\bigr).
\]

\emph{Before observing $t$.}
For the singleton history, $r_0=\alpha^2$, so its primal
optimum is $\lambda_0=2$, with dual optimum
\[
z_{\mathcal H_0}=(1-2\alpha)e_1,
\qquad
\xi_{\mathcal H_0}=\alpha^2.
\]
Since $\ell_s(x)=\alpha\ip{y_s}{x}-\alpha\delta\norm{y_s}^2/2$
and $\norm{y_s}^2=146/100$, the slack of the new cut is
\[
U-\xi_{\mathcal H_0}-\ell_s(z_{\mathcal H_0})
=
\alpha\left(\sigma+\frac{3\delta}{100}\right)
>\frac9{100}.
\]
Since $U$ is unchanged, \Cref{prop:exact-marginal-test} gives
$\vartheta_{\mathcal H_0\cup\{s\}}=2$. The same dual pair remains
optimal, so the aggregation point is unchanged by
\eqref{eq:history-dual-identity}. Strict slack and
\eqref{eq:active-cut-condition} force $\lambda_s^\star=0$, leaving
$(2,0)$ as the unique optimal multiplier vector.

\emph{After observing $t$ without retaining $s$.}
For any feasible multipliers of $\mathcal H_0\cup\{t\}$, write
\[
a=-1-\sigma+\varepsilon,\qquad
u=\lambda_0+a\lambda_t,\qquad v=\beta\lambda_t.
\]
Using $r_i\le\alpha(y_i)_1$ and nonnegativity of the multipliers gives
\[
\sum_i\lambda_i g_i=\alpha(ue_1-ve_2),
\qquad
\sum_i\lambda_i r_i\le\alpha u.
\]
Thus \eqref{eq:history-socp} implies $\alpha^2(u^2+v^2)/2\le\alpha u$.
Completing the square yields
\[
(u-\alpha^{-1})^2+v^2\le\alpha^{-2}.
\]
The multiplier sum is $\lambda_0+\lambda_t=u+(1-a)v/\beta$.
Maximizing this linear expression over the disk gives
\[
\vartheta_{\mathcal H_0\cup\{t\}}
\le
\frac{1+\sqrt{1+((1-a)/\beta)^2}}{\alpha}
\le\frac{M}{\alpha}.
\]

\emph{After observing $t$ with $s$ retained.}
Now $g_s+g_t=\alpha\varepsilon e_1$. Since
$\norm{y_s}^2,\norm{y_t}^2<2$ and $\delta=\varepsilon/12$,
\[
\rho:=r_s+r_t
=
\alpha\varepsilon
-\frac{\alpha\delta}{2}
 \bigl(\norm{y_s}^2+\norm{y_t}^2+2\bigr)
\ge\frac34\alpha\varepsilon.
\]
With $\lambda_0=0$ and $\lambda_s=\lambda_t=\kappa$, the conic
constraint becomes $\kappa^2\alpha^2\varepsilon^2/2\le\kappa\rho$.
Choosing $\kappa=2\rho/(\alpha^2\varepsilon^2)$ makes it tight and gives
\[
\vartheta_{\mathcal H_0\cup\{s,t\}}
\ge2\kappa=\frac{4\rho}{\alpha^2\varepsilon^2}
\ge\frac3{\alpha\varepsilon}.
\]
Comparing the two bounds and using $\varepsilon<3/(C+M)$ yields
\[
\vartheta_{\mathcal H_0\cup\{s,t\}}
-\vartheta_{\mathcal H_0\cup\{t\}}
\ge\frac{3/\varepsilon-M}{\alpha}>C.
\]

Finally,
\[
\max_i\norm{y_i}^2
\le(1+\sigma)^2+\beta^2<2,
\qquad
\max_i\norm{y_i-x_0}^2
\le(2+\sigma)^2+\beta^2<5.
\]
Since $g_i=\alpha y_i$ and
$f(y_i)=\alpha\norm{y_i}^2/2$, all stated data bounds follow.
\end{proof}

\paragraph{Effect on optimal continuation.}
Fix an integer $r\ge0$ and take $n\ge r+3$ in
\Cref{thm:no-threshold-deletion}. After adding $t$, both history spans lie in
$\operatorname{span}\{e_1,e_2\}$, so \eqref{eq:output-dimension} holds
for each history with $q=r$. Since $L=1$, smoothness gives
$D_\star\ge\norm{g_0}=\alpha>0$ for every compatible minimizer.
Dividing \eqref{eq:continuation-guarantee} and
\eqref{eq:continuation-lower-bound} by $D_\star^2/2$ shows that
the optimal worst-case value of the normalized loss
$2(f(x_{\rm out})-f^\star)/D_\star^2$ is
$1/\mathsf W_r(\vartheta_{\mathcal H})$ for either history.
The ratio of this loss after deleting $s$ to the loss with $s$ retained is
\[
\frac{\mathsf W_r(\vartheta_{\mathcal H_0\cup\{s,t\}})}
     {\mathsf W_r(\vartheta_{\mathcal H_0\cup\{t\}})}
\ge\frac{\mathsf W_r(3/(\alpha\varepsilon))}
         {\mathsf W_r(M/\alpha)}
\longrightarrow+\infty\qquad(\varepsilon\downarrow0).
\]
Here $\alpha\to1$ and $\mathsf W_r$ is increasing and unbounded.
Thus discarding a strictly inactive record can increase the optimal
worst-case loss by an arbitrarily large factor at any fixed horizon.

The example also explains why the state sufficient for continuation may
be insufficient for reoptimization. In \Cref{cor:one-solve-initialization},
the update \eqref{eq:generic-ogm-update} uses $x_b$ only through
$\mathsf T_L(x_b)=p_b$. Yet $\mathcal H_0$ and $\mathcal H_0\cup\{s\}$
give the same triple $(p_b,z_{\mathcal H},\vartheta_{\mathcal H})$, and
their parameters differ by at least $C$ after the same new record $t$.
No rule given only the triple and $t$ can therefore recover the updated
parameter for every feasible history.

\paragraph{Safe deletion under global cut domination.}
The test in \Cref{prop:exact-marginal-test} checks the new cuts at a
single point, $z_{\mathcal H}$. To preserve the parameter under future
extensions, it suffices to preserve the entire affine-cut envelope.
Let $\mathcal H_I$ retain the records indexed by $I\subseteq\{0,\ldots,m-1\}$,
including the reference record $0$ and the incumbent record $b$.
Suppose $\max_{i\in I}\ell_i(x)=\max_{0\le i<m}\ell_i(x)$ for every
$x\in\R^n$. Then for every batch $\mathcal S$ with
$\mathcal H\cup\mathcal S$ feasible,
\[
 \vartheta_{\mathcal H_I\cup\mathcal S}
 =\vartheta_{\mathcal H\cup\mathcal S}.
\]
Indeed, retaining $b$ preserves $U$. Appending the same records to both
histories preserves equality of the incumbent bounds and cut envelopes.
By \Cref{prop:possible-minimizers}, the two enlarged histories therefore
have the same set of compatible minimizer--value pairs. With $x_0$ fixed,
\eqref{eq:history-prerate-definition} then gives the same history parameter.

Global cut domination can be checked by linear feasibility.
Write $\ell_i(x)=\ip{g_i}{x}+a_i$, with $a_i=F_i-\ip{g_i}{p_i}$.
For each discarded record $j\notin I$, seek weights satisfying
\[
 \beta_i\ge0\ (i\in I),\qquad \sum_{i\in I}\beta_i=1,\qquad
 \sum_{i\in I}\beta_i g_i=g_j,\qquad
 \sum_{i\in I}\beta_i a_i\ge a_j.
\]
Indeed, these linear constraints give
$\ell_j(x)\le\sum_{i\in I}\beta_i\ell_i(x)\le\max_{i\in I}\ell_i(x)$
for every $x$. Conversely, if $\ell_j$ is dominated, then
$\phi-\ell_j(x)\ge0$ on the nonempty polyhedron defined by
$\phi-\ell_i(x)\ge0$ for $i\in I$. The affine Farkas lemma expresses
$\phi-\ell_j(x)$ as a nonnegative combination of these slacks plus a
nonnegative constant. Comparing coefficients gives precisely the displayed
conditions. Thus the linear test characterizes preservation of the
envelope, which suffices to preserve the history parameter.
The guarantee concerns extensions feasible for the original history,
since discarding records may enlarge the class of compatible objectives.

\section{Conclusion}

The conic program in \Cref{thm:history-compression} converts a feasible
history into an accelerated state. From this state, $q$ additional
oracle calls suffice to guarantee \eqref{eq:continuation-guarantee}.
When $\dim K_{\mathcal H}^\perp\ge q+1$, no deterministic method can
improve its coefficient $\mathsf W_q(\vartheta_{\mathcal H})$.
Repeated nonterminal queries also attain the optimal acquisition
benchmark $\mathsf P^c(\vartheta_{\mathcal H})$ under the dimension
condition of \Cref{thm:standard-acquisition}.

The state sufficient for this continuation bound need not retain all
information relevant to later reoptimization of the history SOCP.
Records with arbitrarily small individual gains can have unbounded
joint value, and even a
strictly inactive record can become essential after one observation.
Retaining the reference record, an incumbent, and the global affine-cut
envelope preserves the history parameter under every feasible extension
of the original records.

\end{document}